\documentclass{article}
\usepackage[T1]{fontenc}
\usepackage{microtype}
\usepackage{graphicx}
\usepackage{booktabs}
\usepackage{longtable}
\usepackage{placeins}
\usepackage{xcolor}
\usepackage[hyperfootnotes=false]{hyperref}

\usepackage[preprint]{icml2027}
\hypersetup{pdfsubject={Preprint}}
\makeatletter
\renewcommand{\printAffiliationsAndNotice}[1]{%
  \global\icml@noticeprintedtrue
  \begingroup
    \let\thefootnote\relax
    \footnotetext{\hspace*{-\footnotesep}\textit{Preprint.}}%
  \endgroup}
\makeatother
\usepackage{amsmath}
\usepackage{amssymb}
\usepackage{mathtools}
\usepackage{amsthm}
\usepackage{enumitem}
\usepackage{needspace}
\usepackage{mathptmx}
\theoremstyle{plain}
\newtheorem{theorem}{Theorem}[section]
\newtheorem{proposition}[theorem]{Proposition}
\newtheorem{lemma}[theorem]{Lemma}
\newtheorem{corollary}[theorem]{Corollary}
\theoremstyle{definition}

\newcommand{\R}{\mathbb{R}}
\newcommand{\1}{\mathbf{1}}
\newcommand{\tr}{\operatorname{tr}}

\newcommand{\EqDraws}{1,350}
\newcommand{\EqPass}{1,329}
\newcommand{\EqRate}{98.4}
\newcommand{\EqPairs}{170}
\newcommand{\EqQpFloor}{99.95}
\newcommand{\EqEngLow}{98}
\newcommand{\EqEngHigh}{96}
\newcommand{\EqAudLow}{96}
\newcommand{\EqAudHigh}{79}

\newcommand{\MeanRemoval}{0.98}
\newcommand{\ScaleOnly}{0.94}
\newcommand{\ControlMaxGap}{3.72}

\newcommand{\VbMainPoolDiff}{+2.7}
\newcommand{\VbMainPoolHi}{+6.2}
\newcommand{\VbMainPoolLo}{\ensuremath{-}0.8}

\newcommand{\PFmaxdiff}{0.09}
\newcommand{\RexMeiBest}{77.54}
\newcommand{\RexMeiOne}{73.32}

\icmltitlerunning{Embedding Scale and Class Counts in Few-Shot Evaluation}

\begin{document}
\twocolumn[
  \icmltitle{What Does a Fixed Probe Measure?\texorpdfstring{\\}{ }Embedding Scale and Class Counts in Few-Shot Evaluation}
  \begin{icmlauthorlist}
    \icmlauthor{Xinyi Shi}{}
  \end{icmlauthorlist}
  \icmlkeywords{embedding evaluation, linear probing, few-shot classification, class imbalance}
  \vskip 0.3in
]
\printAffiliationsAndNotice{}

\enlargethispage{-3\baselineskip}
\begin{abstract}
Text benchmarks often compare encoders by fitting a classifier to each encoder's output. On a task about proposed bills, 19 of 24 encoders tie at $70.4\%$ accuracy because the classifier always predicts the more frequent answer. We derive a sufficient condition under which the vectors vary too little to overcome the score advantage of a more frequent class. Across 16 datasets the classifier omits the class given two examples in 2,599 of 2,600 fits. The bound explains 1,900 omissions without test labels. After standardizing the vectors and balancing class weights, we correct for uncertainty in class centers by changing only the intercepts. Mean accuracy rises from $46.32\%$ to $50.79\%$, while mean recall for the classes with the most examples falls by $10.99$ percentage points.
\end{abstract}

\section{Introduction}
\label{sec:intro}%
\pdfbookmark[0]{1. Introduction}{nav.sec.intro}%

To compare text encoders, we often fit a classifier, or \emph{probe}, to the vectors they produce. In \emph{few-shot} evaluation, each probe has only a few labeled examples. The Massive Text Embedding Benchmark (MTEB) fits logistic regression to each encoder's vectors, or \emph{embeddings}, keeping the encoder fixed \citep{mteb}. Using a common training rule aims to isolate differences between encoders.

\begin{figure}[t]
\centering
\includegraphics[width=\columnwidth]{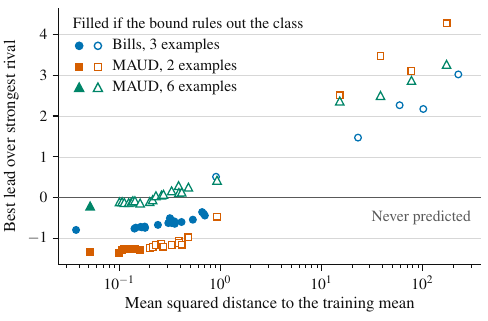}
\caption{Each mark represents one encoder and one class on the first training draw for the bills or MAUD, a nine-class legal task. The vertical axis gives the largest lead over the strongest rival across test inputs. Below zero the class never wins. Our bound detects 29 of the 50 omissions (filled symbols), including all 19 on the bills.}
\label{fig:exclusion}
\end{figure}

Consider CorporateLobbying, which asks whether a bill is relevant to a company \citep{guha2023legalbench}. Seven training examples have one answer and three have the other. For 19 of 24 encoders, the probe predicts the more frequent answer on every bill (Figure~\ref{fig:exclusion}). Their identical accuracy of $70.4\%$ reflects how often that answer is correct (345 of 490).

\citet{dagaramu2026} show that rescaling embeddings can reorder encoders under a fixed penalty. On the bills, the penalty on large coefficients can obscure differences between encoders altogether. If vectors cluster tightly, the coefficients needed to give the less frequent answer a higher score on even one bill can be prohibitively large.

We derive a sufficient condition for such omissions using only the training data and unlabeled test vectors. Across 16 datasets, we rotate the training counts so that each class takes a turn with two examples. The probe omits that class in 2,599 of 2,600 fits. The bound certifies 1,900 of these omissions even for an exact solution of the training problem.

Equal class weights restore both answers on the bills. Yet we estimate one class center, the mean embedding, from just three examples. Uncertainty in a center inflates its expected squared distance from a test input. To reduce this bias, we shift the decision boundary without rotating it. On 25 new datasets we compare this correction with reallocating 24 labels. With equal weight for classes and datasets, the most even split outperforms all corrections tested on the most uneven split.

\Needspace{10\baselineskip}
\section{A bound on class omission}
\label{sec:theory}%
\pdfbookmark[0]{2. A bound on class omission}{nav.sec.theory}%

If every bill had the same vector, the best logistic fit would assign the two answers probabilities of $7/10$ and $3/10$. The score difference is the log ratio of these probabilities, $\log(7/3)\simeq0.847$. We bound how much the actual bill vectors can change that lead.

\subsection{The logistic probe}
\label{sec:setup}\label{sec:theory-scale}
The training set, or \emph{support}, consists of $n$ labeled vectors $(e_i,y_i)$ with $e_i\in\R^d$ and $n_k>0$ examples of each class $k=1,\ldots,K$. For a test input (query) $x$, the probe predicts the class with the largest score $w_k^\top x+b_k$, where $w_k$ is the slope and $b_k$ the intercept.

We fix a rule for ties and minimize
\begin{equation}
\label{eq:probe}
 F_t(W,b)=\tfrac12\|W\|_F^2+
 t\sum_{i=1}^n\ell(We_i+b,y_i),
\end{equation}
where $\ell(g,y)=\log\sum_j e^{g_j}-g_y$ is the loss for scores $g$ and label $y$. The squared norm sums the squares of all entries of the slope matrix $W$. The intercepts $b$ are unpenalized and sum to zero. Our results concern the exact minimum. Larger $t>0$ gives more weight to fitting the labels. In scikit-learn \citep{sklearn}, larger $C$ means a weaker penalty. We have $t=\alpha_K C$ with $\alpha_K=1$ except for a single binary score, where $\alpha_2=1/2$ (Appendix~\ref{app:frequency}).

We measure how tightly the vectors cluster by their root mean squared distance $s$ from the training mean $\mu$. For $s>0$ we can express each vector in units of this spread,
\begin{equation}
\label{eq:spread}
\mu=\tfrac1n\sum_i e_i,\quad
s^2=\tfrac1n\sum_i\|e_i-\mu\|^2,\quad z=(e-\mu)/s .
\end{equation}
We use the same $\mu,s$ for test vectors. Unit length does not fix the spread. For unit vectors, $s^2=1-\|\mu\|^2$ approaches zero as the vectors align.

\subsection{Vector scale and the effective penalty}
Halving all vectors requires twice the slope for the same scores. The penalty then quadruples. The next result extends the scaling identity of \citet{dagaramu2026} to translations and length-preserving maps.
\begin{proposition}[Effective constant]\label{prop:scale}\label{def:curve}
For $a>0$, $Q^\top Q=I$ and a common translation $c$, fitting on $aQe+c$ at $C$ gives the same centered scores as fitting on $e$ at $Ca^2$. If $A_j(u)$ is the test accuracy of model $j$ at library constant $u$ on unit-spread features for this draw, then
\begin{equation}
\label{eq:official}
 A^{\rm raw}_j(C)=A_j(Cs_j^2).
\end{equation}
\end{proposition}
\begin{proof}
Writing $V=aW'Q$ preserves the scores after absorbing $W'c$ into the intercept. The minimum squared norm of $W'$ at fixed $V$ is $\|V\|_F^2/a^2$, attained at $VQ^\top/a$. Multiply the objective by $a^2$. The second claim follows on writing $e=sz+\mu$.
\end{proof}

Thus two encoders evaluated at the same $C$ can face very different penalties relative to the loss. Even drawing new training examples for one encoder can change $Cs^2$.

\paragraph{Preserving retrieval order.}\label{sec:theory-cone}\label{prop:invisible}
In cosine retrieval, a query ranks items by the cosine of the angle between their vectors. For unit vectors, add a common coordinate and rescale the others via $T_a(e)=(\sqrt{1-a^2},ae)$, $0<a\le1$. Then
\begin{equation}
\label{eq:cone}
 \langle T_ax,T_ay\rangle=1-a^2+a^2\langle x,y\rangle .
\end{equation}
All vectors remain unit length. Every cosine ranking and tie is preserved, as is the ability to separate classes by linear scores. Yet the spread shrinks by $a$, changing the effective setting by a factor of $a^2$.

\subsection{The score advantage of a frequent class}
\label{sec:curve}\label{sec:limits}
In standardized coordinates, setting $t=\alpha_K Cs^2$ preserves the fitted scores. We can now separate the contributions of counts and geometry. Write $\nu_k$ for the mean of class $k$, $D=\max_{i,r}\|z_i-z_r\|$ for the training diameter and $R_x=\max_i\|x-z_i\|$ for the distance from query $x$ to the farthest training point.

\begin{theorem}[Frequency and geometry]\label{thm:frequency}
Let $g_k(x)=w_k^\top x+b_k$ be the fitted scores on the standardized coordinates. For any distinct $k,l$,
\begin{equation}
\label{eq:frequency}
\left|g_k(x)-g_l(x)-\log\frac{n_k}{n_l}\right|
 \le t(n_k+n_l)D R_x .
\end{equation}
Consequently, on any fixed finite test set, only classes of maximal training count can win for sufficiently small $t$. Within a set of tied maximal counts, a unique maximizer of $\nu_k^\top x$ eventually wins.
\end{theorem}
The fitted probabilities for each class sum to its training count because the intercepts are unpenalized (Appendix~\ref{app:frequency}). For the bills, the right side of Equation~(\ref{eq:frequency}) bounds how much the text can change the $0.847$ lead. If it is smaller than $0.847$ on every bill, we already know all 490 answers the probe will give.

\paragraph{A sharper test.}
The diameter bound can be loose if the most distant training points differ along directions irrelevant to the query. We therefore bound the gain of class $k$ over a more frequent rival $l$ using projections onto $x-z_i$ for each training point $z_i$.

Let $Z$ contain the training vectors as rows. Form $G$ by subtracting the class fractions from each row of the label matrix, whose entry $(i,k)$ is one if $y_i=k$ and zero otherwise. Let $d_{kl}=\mathbf e_k-\mathbf e_l$ be the difference between the two class coordinate vectors. We bound the change in the score gap from $z_i$ to $x$ by $u_i$, computed as follows.
\begin{align}
 V&=\tfrac{t}{4}ZZ^\top G,\qquad h_i=Z(x-z_i),\notag\\
 u_i&=t\left[h_i^\top(G-V)d_{kl}
             +\sqrt{2}\|V\|_F\|h_i\|\right]_+ .
 \label{eq:exclusion}
\end{align}
Here $[a]_+=\max(a,0)$. Define $B_{kl}(x)$ as the average of the largest $n_k+n_l$ values of $u_i$. For the bills, we compare the mean of all ten bounds with $0.847$.

\begin{theorem}[Class exclusion]\label{thm:exclusion}
For the unweighted objective in Equation~(\ref{eq:probe}) with a free intercept, suppose $B_{kl}(x)<\log(n_l/n_k)$. At every coefficient $0<t'\le t$ the exact optimum satisfies
\[
 g_k(x)-g_l(x)\le B_{kl}(x)-\log(n_l/n_k)<0.
\]
\end{theorem}
\paragraph{Proof idea.}
Let $U$ denote the fitted training probabilities after subtracting the observed class fractions. Each row sums to zero by construction, and each column sums to zero by optimality of the intercepts. It follows that
\[
 2\|U\|_F^2\le t\langle U,ZZ^\top G\rangle_F
             =4\langle U,V\rangle_F
\]
at every $t'\le t$ (Appendix~\ref{app:exclusion}). Here the inner product sums entrywise products and $\|\cdot\|_F$ is its associated norm. Completing the square puts $U$ in a ball of radius $\|V\|_F$ around $V$. Maximizing over this ball bounds the increase in the score difference from $z_i$ to $x$ by $u_i$. The two rivals together receive $n_k+n_l$ units of probability across the training examples, at most one per example. The largest possible weighted average therefore uses the $n_k+n_l$ largest bounds.

\paragraph{Testing for omission.}
To rule out class $k$ on the entire test set, it suffices to find a rival satisfying Theorem~\ref{thm:exclusion} for each query. The rival can vary across queries. A single unresolved query leaves the test inconclusive. With equal counts the gap vanishes, and geometry determines the winner at small $t$ (Appendix~\ref{app:limits}).

\section{Encoder comparisons at different scales}
\label{sec:measure}%
\pdfbookmark[0]{3. Encoder comparisons at different scales}{nav.sec.measure}%

We test the bound on the legal tasks and then isolate the effect of rescaling on encoder rankings. Our reference, \emph{Official}, uses MTEB's default logistic probe at $C=1$ on the original vectors \citep{mtebcode}. We report accuracy as the percentage of correct predictions and differences in percentage points (pp).

\subsection{Class omission on the bill task}
For the multilingual E5-large-instruct encoder, the ten training vectors have squared spread $s^2=0.0374$. Across all 490 test cases, the largest bound $B_{kl}(x)$ for the answer with three examples against the one with seven is below $0.050$. Even on the most favorable bill, a change of $0.050$ cannot overcome a deficit of $0.847$. After fitting, the closest the less frequent answer comes to winning is a gap of $-0.799$.

Across 24 encoders, the sharper test identifies all 19 constant classifiers (Figure~\ref{fig:exclusion}). The diameter bound identifies just one. All 19 classifiers remain constant at a tighter solver tolerance (Appendix~\ref{app:scale}). MAUD tests whether the bound extends to nine classes. Two classes have fewer examples than the other seven. Across encoders on the first training draw, these classes go unpredicted 31 times. Our test identifies ten of those absences (Table~\ref{tab:exclude}).

The two terms in Equation~(\ref{eq:frequency}) suggest different interventions. Dividing each encoder's vectors by its training spread increases the number of constant classifiers on the bills from 19 to 22. Balancing the classes changes each bill's contribution to the training loss. Each of the three examples now counts $7/3$ times as much as each of the seven. This removes the count advantage in Equation~(\ref{eq:frequency}) (Lemma~\ref{lem:weighted}). All 24 classifiers use both answers at either scale. On the original vectors, mean accuracy rises from $71.4\%$ to $75.1\%$.

\begin{figure}[t]
\centering
\includegraphics[width=\columnwidth]{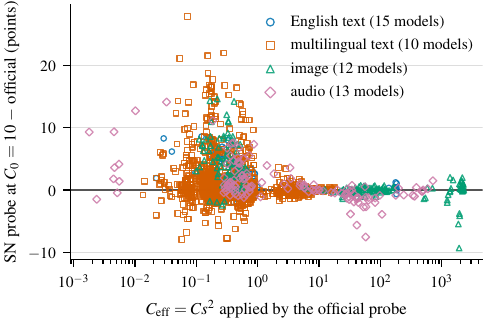}
\caption{Scale normalization (SN) brings the training spread to one. We refit with the same setting $C_0=10$ for all encoders. All four suites show gains and losses. Each point shows the mean accuracy change in percentage points for one encoder and task within a suite. The horizontal axis gives the original effective setting $Cs^2$.}
\label{fig:gain}
\end{figure}

\subsection{Rank changes under rescaling}
Multiplying all E5 vectors by ten preserves every cosine similarity. Across twelve English tasks its mean accuracy nevertheless rises from \RexMeiOne\% to \RexMeiBest\%, moving it from seventh to third among 19 encoders. The larger vectors let the probe produce the same scores with smaller coefficients, reducing the penalty.

\Needspace{3\baselineskip}
Feature normalization can stabilize visual probes \citep{lee2023}. We rescale one encoder at a time across text, image, audio and video benchmarks. Its rank changes in 97 of 219 comparisons, at least once per set of tasks and encoders (Appendix~\ref{app:scale}).

Removing a common direction changes both angles and spread. We project out the mean direction of the unlabeled test vectors and renormalize each vector \citep{ren2025}. Across 19 encoders and eight English tasks, this raises mean accuracy by \MeanRemoval{} points. Simply rescaling the original vectors to match the new training spread on the same ten draws gives \ScaleOnly{} points. For individual encoder--task pairs, the gains differ by up to \ControlMaxGap{} points.

Across 1,976 comparisons, refitting at unit spread with $C_0=10$ can help or hurt (Figure~\ref{fig:gain}). E5 gains $27.87$ points on PerShopDomain, where its original effective setting is $0.072$. An image encoder loses $9.32$ points on aircraft recognition.

A separate scale-invariant probe met our mean accuracy targets, with most gains outside text. It improved 14 of 27 groups of related tasks, short of the 19 required by our internally preregistered transfer test (Appendix~\ref{app:benchmark}).

\section{Class omission under rotating counts}
\label{sec:main}\label{sec:method}%
\pdfbookmark[0]{4. Class omission under rotating counts}{nav.sec.main}%

The bill task confounds label identity with training count. To separate them, we keep the test set fixed and rotate the counts across labels.

\subsection{A controlled rotation}
For three classes, the allocations cycle through $(2,6,8)$, $(8,2,6)$ and $(6,8,2)$. If one class is intrinsically hard to recognize, it should be omitted across allocations. If the training count drives omission, the omitted label should rotate with the count of two.

We apply this design to 16 text datasets with two to seven classes. One class receives two examples, another six and each remaining class eight. We use multilingual E5-small on all 16 datasets and MiniLM on the ten English ones. With 100 draws per encoder and dataset, this yields 2,600 fits per method. The encoders share draws on English tasks, and all methods use identical examples within each draw. We repeat the comparison with eight examples per class (Appendix~\ref{app:roster}).

\begin{table}[t]
\centering
\caption{Omissions of the class with two examples. The \emph{Absent} column counts fits in which the probe never predicts that class. \emph{Detected} counts the absences that Theorem~\ref{thm:exclusion} establishes using the training data and unlabeled test vectors.}
\label{tab:omissions}
\small
\begin{tabular*}{\linewidth}{@{\extracolsep{\fill}}llrrr@{}}
\toprule
Classes & Encoder & Fits & Absent & Detected\\
\midrule
Two & E5 & 400 & 400 & 400 \\
 & MiniLM & 300 & 300 & 300 \\
\midrule
Three or more & E5 & 1,200 & 1,200 & 1,200 \\
 & MiniLM & 700 & 699 & 0 \\
\midrule
Total &  & 2,600 & 2,599 & 1,900 \\
\bottomrule
\end{tabular*}

\end{table}

\subsection{Omission follows the training count}
Across 469,535 test cases belonging to the two-example class, including repeated uses of each test input, the standard probe predicts that class just once, correctly. It never predicts the class in the other 2,599 fits.

We applied the bound to the stored vectors after scoring, withholding the test labels from this calculation (Table~\ref{tab:omissions}). It detects every omission for E5 and every one for MiniLM on two-class tasks, 1,900 in all. For MiniLM on tasks with more than two classes, it misses all 699. On 465 of those draws it cannot rule out the class on even a single query (Table~\ref{tab:textexclude}). An undecided result gives little reassurance.

\paragraph{Recall after class weighting.}
A class's \emph{recall} is the fraction of its test examples classified correctly. Giving each class equal total weight raises mean recall for the class with two examples from below $0.01\%$ to $14.04\%$. Recall for the classes with the most examples falls from $79.73\%$ to $69.21\%$ (Table~\ref{tab:support}). Two examples can carry as much weight as eight and still give a less precise estimate of the class center.

\section{Correcting for uncertainty in class centers}
\label{sec:offset}%
\pdfbookmark[0]{5. Correcting for uncertainty in class centers}{nav.sec.offset}%

Equal weighting removes the frequency advantage in the training objective, but the probe must still estimate the position of each class. On the bill task, if the examples are independent and the classes have equal total variance, the center estimated from three bills has $7/3$ times the expected squared error of the center estimated from seven.

\subsection{Bias in distances to estimated centers}
Let $c_k$ be the population center of class $k$ and $\hat c_k$ the mean of $n_k$ independent examples in the original coordinates. For a fixed test vector $x$,
\[
 \mathbb E\|x-\hat c_k\|^2=\|x-c_k\|^2+\frac{\tr\Sigma_k}{n_k},
\]
where $\tr\Sigma_k$ is the sum of the within-class variances. The cross term vanishes because $\mathbb{E}\hat c_k=c_k$. Even for a bill equally far from both population centers, the expected squared distance is larger for the smaller sample if the total variances are equal.

Distance corrections estimate this bias for each class \citep{chan2009,aoshima2014}. We share a variance estimate across classes. In standardized coordinates, write $v$ for the average across classes of their estimated total variances, using divisor $n_k-1$ within each class. A nearest-centroid classifier favors the closest center, scoring class $k$ by $-\|x-\nu_k\|^2$. Adding $v/n_k$ to each score gives a larger bonus to classes with fewer examples. We call this rule \emph{Pooled}.

\paragraph{An intercept correction.}
A sufficiently large bonus can assign even a rival's center to the smaller class. To control this displacement, we start with a logistic probe (\emph{Base}) on standardized vectors at $C_0=1$. Each example receives weight $n/(Kn_k)$, giving all classes equal total weight. Changing only the intercepts translates each pairwise boundary without rotating it.

\subsection{A limit on the shift for two classes}
Write $L$ for the class with fewer examples and $H$ for the other. Let $m$ be the midpoint of the sample centers and $d=\nu_L-\nu_H$. Base favors $L$ when its score difference $f(x)=w^\top(x-m)+b$ is positive. At the midpoint this difference is $b$. At the two centers it is $b+A$ and $b-A$, where $A=w^\top d/2$.

We call the correction \emph{Spectral} because it depends on the eigenvalues of a matrix of class centers. In the binary case the only relevant eigenvalue measures squared separation adjusted for sample size.
\begin{proposition}[Binary displacement]\label{prop:binary}
Let $q=\|d\|^2>0$, $\tau=(n_H-n_L)/n$ and $r=1/n_L+1/n_H$. For $2\le n_L\le n_H$ the Spectral rule below with $\gamma=0.8$ gives
\begin{equation}
\label{eq:binary}
 f_*(x)=w^\top(x-m)+A\gamma\tau\min(1,rv/q).
\end{equation}
For the exact fit $A>0$. A shift favors $L$ precisely when the new intercept exceeds $b$.
\end{proposition}

The ratio $rv/q$ compares the estimated noise in the difference of centers with their observed separation. Along the line between them, Pooled places the boundary a fraction $\tau rv/q$ of the way from $m$ to $\nu_H$. For Spectral the fraction is $\gamma\tau\min(1,rv/q)$. For the bills, $\tau=0.4$. The new boundary lies at most $32\%$ of the way from the midpoint to the seven-example center. The probe therefore assigns each center to its own class. The effect on new bills depends on which ones change sides.

\subsection{One consistent shift for each class}
With three or more classes, pairwise boundary shifts must be consistent. Raising one class score changes its comparison with every rival. We therefore estimate one adjustment, or \emph{offset}, per class from the separations between centers.

Let $M$ stack the class means and let $J_{ij}$ be the average score for output $j$ on training examples of class $i$. For binary scores use $(f/2,-f/2)$. Assume at least two examples per class and $v>0$.

\paragraph{Discounting noisy directions.}
Scale the means by $D_n=\operatorname{diag}(\sqrt{n_i})$. Before standardization this gives the errors of the centers equal expected squared length if classes have equal total variance (Equation~(\ref{eq:noisegram})). To remove the common mean direction, project $D_n M M^\top D_n$ on both sides onto the subspace perpendicular to $D_n\1$. Let the columns of $U$ be an orthonormal eigenbasis on that subspace, with eigenvalues $h_r$. Our adjusted scores are
\begin{equation}
\label{eq:shrink}
\begin{aligned}
 T&=J-\gamma D_n^{-1}U\operatorname{diag}(\rho_r)U^\top D_n J,\\
 \rho_r&=v/\max(h_r,v),\qquad \gamma=0.8.
\end{aligned}
\end{equation}
When $h_r$ is large relative to $v$, the centers are well separated in this direction and the adjustment is small. At or below the estimated noise level $v$, we discount the contrast by $80\%$.

\paragraph{Boundary placement.}
For each pair, $a_{ij}=T_{ii}-T_{ij}$ measures how much class $i$ favors its own label over $j$. We add a constant $\delta_i$ to each fitted score for class $i$ to maximize the smallest estimated advantage
\begin{equation}
\label{eq:cycle}
 \min_{i\ne j} (a_{ij}+\delta_i-\delta_j).
\end{equation}
To achieve a value $b_0$, we need $\delta_j-\delta_i\le a_{ij}-b_0$. View each $a_{ij}$ as the length of a directed edge. Around any cycle the offsets cancel, so its average length bounds $b_0$. At the smallest cycle mean \citep{karp1978}, subtracting $b_0$ leaves no negative cycle. Shortest distances from any vertex then satisfy the inequalities. We average these distances over starting vertices and center the result across classes.

\begin{proof}[Proof of Proposition~\ref{prop:binary}]
There is one contrast eigenvalue, $q/r$. The mean score differences $b+A$ and $b-A$ shrink toward their weighted mean $b-\tau A$ by a fraction $\gamma\min(1,rv/q)$. Equalizing the two margins in Equation~(\ref{eq:cycle}) subtracts the ordinary mean of the adjusted differences. This gives Equation~(\ref{eq:binary}). The slope equation in Appendix~\ref{app:signal} gives $A>0$.
\end{proof}

\subsection{Errors corrected and introduced}
\label{sec:switches}%
\pdfbookmark[1]{Errors corrected and introduced}{nav.sec.window}%
For two classes, a change can affect only test cases between the old and new boundaries. Suppose the score difference increases by $\eta>0$. Only queries with $f(x)$ in $I=[-\eta,0)$ switch to $L$ when ties favor $L$. If ties favor $H$, the open and closed ends exchange. Let $P_i(I)$ be the fraction of class $i$ in this interval. If class $L$ accounts for a fraction $\pi$ of queries, the accuracy gain is exactly
\begin{equation}
\label{eq:band}
 \pi P_L(I)-(1-\pi)P_H(I).
\end{equation}
The first term counts corrections and the second counts new errors, both as fractions of the test set. For equal class importance use $\pi=1/2$.

\begin{figure}[t]
\centering
\includegraphics[width=\columnwidth]{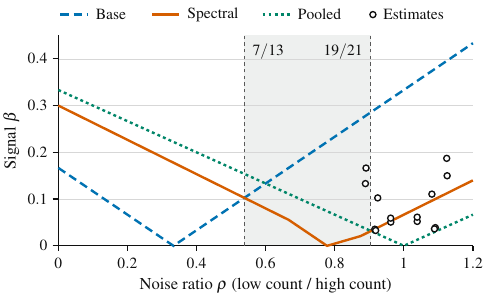}
\caption{With two and six training examples, both limiting recalls equal one above a method's curve. Spectral needs the least signal inside the shaded band. Circles show the median noise ratio and signal over 50 draws for each of 14 settings (Appendix~\ref{app:reference}).}
\label{fig:window}
\end{figure}

\subsection{Reversals under unequal class variances}
\label{sec:window}%
\pdfbookmark[1]{Reversals under unequal class variances}{nav.sec.reverse}%
\paragraph{Assumptions.}
The two classes need not be equally variable. To see how this affects the choice of correction, keep the counts fixed as the original dimension $p$ grows. Measure each class's noise by its average variance per coordinate. Let these quantities tend to $\rho>0$ and $1$ for $L$ and $H$. The signal $\beta$ is the limiting squared distance between population means divided by $p$. We assume independent examples, concentration of squared noise lengths and negligible cross products on this scale (Appendix~\ref{app:limitproof}).

\begin{theorem}[Signal required for both classes]\label{thm:window}
Set $u=\rho/n_L$, $v_H=1/n_H$ and $H_0=r(\rho+1)/2$. For exact logistic fits take $c=0$ for Base and $c=\gamma\tau$ for Spectral. Their limiting bias is
\begin{equation}
 B_c=u-v_H-c\min\{\beta+u+v_H,H_0\}.
 \label{eq:threshold}
\end{equation}
Use $B=B_c$ for these fits and $B=r(\rho-1)/2$ for Pooled. Away from a zero margin, conditional recalls converge in probability to the indicators of $\beta>B$ for $L$ and $\beta>-B$ for $H$.
\end{theorem}

Both recalls tend to one when $\beta>|B|$. The fitted slope aligns with the difference of sample means. Estimation error leaves Base with bias $u-v_H$. Pooled cancels it at equal noise but can overcorrect when $L$ has lower variance.

At counts $(2,6)$, Spectral needs the least signal exactly when $7/13<\rho<19/21$ (Figure~\ref{fig:window} and Corollary~\ref{cor:crossing}). At $\rho=0.6$ and $\beta=0.1$, Base loses $L$, Pooled loses $H$ and Spectral recovers both. At $\rho=1$, Pooled needs $\beta>0$ and Spectral needs $\beta>1/15$.

\section{Accuracy and recall after correction}
\label{sec:panel}%
\pdfbookmark[0]{6. Accuracy and recall after correction}{nav.sec.panel}%

On the 16 datasets in Section~\ref{sec:main}, we compare accuracy with \emph{balanced accuracy} (BA), the mean of class recalls. Accuracy weights each test example equally, whereas BA gives equal weight to each class.

\begin{table}[t]
\centering
\caption{Accuracy, balanced accuracy (BA) and class recall (\%) on the 16 datasets with unequal training counts. We average each measure across datasets. Fewest and Most give recall for the classes with the fewest and most training examples. Base and Spectral share the same fitted slopes. Pooled and its capped variant Cap are retrospective comparisons.}
\label{tab:support}
\small
\begin{tabular*}{\linewidth}{@{\extracolsep{\fill}}lrrrr@{}}
\toprule
& \multicolumn{2}{c}{Overall} & \multicolumn{2}{c}{Recall by count}\\
\cmidrule(lr){2-3}\cmidrule(l){4-5}
Probe & Accuracy & BA & Fewest & Most\\
\midrule
Official & $39.76$ & $40.38$ & $<0.01$ & $79.73$ \\
Weighted & $46.77$ & $47.79$ & $14.04$ & $69.21$ \\
\midrule
Base & $46.32$ & $47.30$ & $10.16$ & $70.29$ \\
Spectral & $50.79$ & $51.92$ & $39.45$ & $59.30$ \\
\midrule
Pooled & $50.52$ & $51.42$ & $54.25$ & $50.24$ \\
Cap & $50.78$ & $51.60$ & $37.07$ & $59.53$ \\
\bottomrule
\end{tabular*}

\end{table}

\subsection{The contribution of the boundary shift}
\label{sec:mechanism}%
\pdfbookmark[1]{The contribution of the boundary shift}{nav.sec.mechanism}%

Changing only the intercepts of Base raises mean accuracy from $46.32\%$ to $50.79\%$ and BA from $47.30\%$ to $51.92\%$ (Table~\ref{tab:support}). Both metrics improve on all 16 datasets. With eight examples per class, the same correction lowers the two means by $0.14$ and $0.07$ points.

Because method selection can inflate estimated gains \citep{cawley2010}, we compare these results with those on the two development panels used to select Spectral (Appendix~\ref{app:roster}). We chose the $0.8$ discount on the first panel. The accuracy gains over Base on the two panels were $3.69$ and $4.29$ points.

On the evaluation datasets, the shift accounts for $4.47$ of the $11.03$ accuracy points separating Official and Spectral. The other $6.56$ points reflect changes in fitting the probe. Giving classes equal weight raises accuracy from $39.76\%$ to $46.77\%$ (\emph{Weighted}). Standardization and a tighter solver tolerance bring it to $46.32\%$ (Base).

The planned grouping combines four media datasets in one group and three social media datasets in another. The other nine stand alone. In nine of the eleven groups, Spectral improved both metrics over all three prespecified references (Official, Weighted and the reduced scale-invariant probe). If the groups are independent and their mean win probability is at most one half, the chance of at least nine wins is bounded by $67/2048\approx 0.0327$ (Appendix~\ref{app:inference}).

\begin{figure}[t]
\centering
\includegraphics[width=\columnwidth]{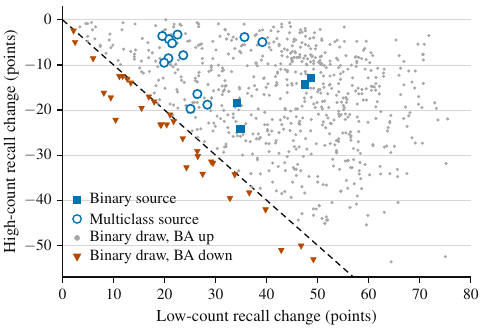}
\caption{Recall changes from Base to Spectral in percentage points. Large symbols give means for 16 datasets. Small symbols show 700 training draws on four binary datasets. In the 32 draws below the dashed line (triangles), the loss exceeds the gain and balanced accuracy falls.}
\label{fig:groups}
\end{figure}

In all 700 draws on binary tasks with unequal counts, the boundary moves in favor of the class with two labels. Counting the cases between the two boundaries (Equation~(\ref{eq:band})) gives 95,336 corrected errors and 38,402 new errors across repeated test cases. BA falls on 32 draws and ordinary accuracy on 42. On 15 draws one metric rises while the other falls.

On all 16 datasets, recall rises for the class with the fewest examples and falls for those with the most (Figure~\ref{fig:groups}). The mean changes are $+29.29$ and $-10.99$ points. The same class can play both roles across draws.

\subsection{Pooled versus Spectral on the 16 datasets}
The simpler centroid correction, Pooled, recovers most of the gain over Base, reaching $50.52\%$ accuracy. Compared with Spectral, it gives the least sampled class $14.80$ more points of recall and the most sampled classes $9.06$ fewer. The direction of this trade-off is the same on all 16 datasets, yet its effect on balanced accuracy depends on the number of classes.

\paragraph{Two classes.}
Pooled beats Spectral on both accuracy and BA on all four binary datasets. Along the line between the sample centers, it gives more room to the class with fewer examples. Yet its boundary never goes past the other center on these data. Even the largest move covers only $78\%$ of the distance from the midpoint to the other center. In all 100 draws with a noise ratio estimate in the shaded band of Figure~\ref{fig:window}, the estimated signal already clears both thresholds (Appendix~\ref{app:reference}). Here the model never predicts that only Spectral will recover both classes.

\paragraph{Three or more classes.}
Spectral beats Pooled in BA on all twelve multiclass datasets. Consider the $(2,6,8)$ rotation. A correction favoring the first class can now take examples from either of the other two. Each class contributes its recall divided by the number of classes to BA. Across the twelve datasets, switching from Pooled to Spectral costs an average of $3.57$ points from the class with two labels and returns $1.08$ from the one with six. The classes with eight contribute another $3.51$ points. On every dataset this last term turns a loss into a gain (Table~\ref{tab:roles}). Binary draws have no such term.

To isolate the role of logistic scores, we reduce the Pooled bonus to $0.8v/n_k$ and limit it in directions where the class centers are hard to distinguish. This gives the centroid rule \emph{Cap} (Appendix~\ref{app:centroid}). Its overall accuracy of $50.78\%$ nearly matches Spectral. In multiclass BA, Spectral gains $0.437$ points over Cap. Choosing offsets by shortest paths accounts for $0.274$ points with centroid scores. Switching to logistic scores adds the remaining $0.163$ (Table~\ref{tab:centroids}).

\subsection{A fixed budget on 25 new datasets}
\label{sec:budget}%
\pdfbookmark[1]{A fixed budget on 25 new datasets}{nav.sec.budget}%

Balancing the classes in Section~\ref{sec:main} also increased the number of labels by eight. To separate allocation from sample size, we hold the budget at 24 labels and vary the counts. For three classes, the allocations range from $(8,8,8)$ to $(4,8,12)$. We specified the comparisons, including both centroid rules, before applying two new encoders to 25 new datasets. The 11 binary and 14 multiclass datasets cover tasks ranging from question classification to identifying a traveler's intent. All methods share the same training and test inputs within each of 120 draws per dataset, encoder and allocation (Appendix~\ref{app:budget}).

We also repeated the rotation from Section~\ref{sec:main}, which assigns two and six examples to two classes and eight to each remaining class. Official omitted the two-example class in 5,998 of 6,000 fits. On every multiclass dataset the classes with eight labels again turned a BA loss against Pooled into a gain for Spectral.

\begin{table}[t]
\centering
\caption{Balanced accuracy (\%) for the most even and most uneven allocations of 24 labels. Change is the effect of moving from even to uneven, in points. The last two columns split the uneven result into 11 binary and 14 multiclass datasets.}
\label{tab:24labels}
\small
\begin{tabular*}{\linewidth}{@{\extracolsep{\fill}}lrrrrr@{}}
\toprule
& \multicolumn{3}{c}{All 25 datasets} & \multicolumn{2}{c}{Uneven split}\\
\cmidrule(lr){2-4}\cmidrule(l){5-6}
Probe & Even & Uneven & Change & Binary & Multi\\
\midrule
Base & 47.83 & 45.68 & $-2.15$ & 52.77 & 40.11 \\
Spectral & 47.74 & 47.03 & $-0.71$ & 54.58 & 41.10 \\
\midrule
Pooled & 47.59 & 46.66 & $-0.93$ & 54.72 & 40.33 \\
Cap & 47.65 & 46.88 & $-0.76$ & 54.62 & 40.80 \\
\bottomrule
\end{tabular*}

\end{table}

All four rules in Table~\ref{tab:24labels} achieve their highest mean BA with the most even split. Base reaches $47.83\%$, above the best result on the most uneven split ($47.03\%$ for Spectral). As counts become less even, the average loss is $2.15$ points for Base and $0.71$ for Spectral. On 21 of 25 datasets, Spectral gains more over Base with the most uneven split than with the most even one.

On the most uneven 24-label split, Spectral beats both centroid rules in BA on 13 of 14 multiclass datasets. Its mean gains are $0.77$ points over Pooled and $0.30$ over Cap. On binary tasks, the most uneven split gives six examples to one class and eighteen to the other. Here Pooled beats Spectral on 8 of 11 datasets.

\paragraph{The effect of the metric.}
The multiclass comparison reverses for ordinary accuracy, where Cap leads Spectral. Most of the difference comes from ATIS, a dataset of travel requests. Flights account for 387 of 480 test queries. Switching to Spectral reduces recall for this intent by $3.64$ points. Counting each query equally gives an accuracy loss of $2.80$ points, while counting each intent equally gives a BA gain of $0.22$ points on the same predictions. In a retrospective check without ATIS, Cap's accuracy lead across multiclass datasets fell from $0.205$ to $0.005$ points.

\section{Limitations}
\label{sec:discussion}%
\pdfbookmark[0]{7. Limitations}{nav.sec.discussion}%

The exclusion bound can be conservative. On identical draws from seven multiclass datasets it detected every omission of the two-example class by E5 and none by MiniLM (Appendix~\ref{app:coverage}).

Evidence for consistent gains depends on grouping. Across the 16 datasets, merging any two groups leaves all six mean gains positive but raises the probability bound above $0.05$ in 39 of 55 mergers (Appendix~\ref{app:choice}). Under the original rotation on new data, Spectral beats both centroids in BA on 12 of 14 multiclass datasets, or four of six domains after aggregation (Appendix~\ref{app:budget}).

We held out the 25 datasets and both encoders during method selection. Public records cannot establish which inputs the encoders saw during training. In a retrospective check, we excluded 169 of 11,304 test cases with a matching input or field of at least eight tokens in public corpora. All three win counts were unchanged (Appendix~\ref{app:budget}).

\section{Related work}
\label{sec:related}%
\pdfbookmark[0]{8. Related work}{nav.sec.related}%

\paragraph{Scale in representation evaluation.}
A probe can adapt to the scale of each representation by selecting its penalty on validation data \citep{kornblith2019}. In MTEB the default setting is fixed \citep{mtebcode}. This distinction matters because the same scores require larger coefficients on smaller features. \citet{eger2019} found that normalizing sentence embeddings can change their ranking. \citet{dagaramu2026} derive the $Ca^2$ identity and demonstrate rank changes on MTEB.

We show why class omission can persist after normalization. Even vectors of unit length may be nearly parallel, leaving so little variation that the class counts determine which labels the probe can predict. Our bound relates the score advantage of a frequent class to variation in the directions relevant to each query.

\paragraph{Certifying predictions.}
Safe screening uses bounds on the optimizer to eliminate variables before fitting \citep{ndiaye2015}. \citet{shibagaki2015} bound binary scores to certify validation errors as the penalty varies. Our analysis uses a constraint on the fitted probabilities. Because the intercepts are unpenalized, the probabilities assigned to each class must sum to its training count. This allows a different rival to rule out the same class on each query, without knowing the test labels.

\paragraph{Unequal class counts.}
Two standard approaches to few-shot classification are to assign each query to the nearest class mean \citep{wang2019simpleshot} and to fit logistic regression on frozen features \citep{tian2020rethinking}. Both rely on the small labeled sample, whose imbalance can impair performance \citep{ochal2023}. Frequency corrections can enter the training loss, as in Balanced Softmax \citep{ren2020balanced}, or adjust the fitted scores \citep{menon2021}.

Equal class weights leave a second source of error. Classes with fewer examples can have less precise centers. Corrected distance classifiers estimate the resulting bias in squared distances \citep{chan2009,aoshima2014}. We derive the corresponding bias for class-balanced logistic regression and identify when pooling variance estimates across classes can reverse the benefit of a correction. By fixing the slopes, we isolate the contribution of the boundary shift.

\section{Conclusion}\label{sec:conclusion}%
\pdfbookmark[0]{9. Conclusion}{nav.end.body}%

On the bill task, 19 encoders tie at $70.4\%$ because the probe gives a single answer. The same behavior recurs across datasets as the least frequent label changes. For encoder comparisons, the set of predicted classes and the stability of rankings under rescaling reveal information that accuracy alone conceals.

At 24 labels, Base with the most even allocation achieved $47.83\%$ mean balanced accuracy, compared with at most $47.03\%$ for any correction on the most uneven allocation. When counts are fixed, the choice depends on the task. Pooled generally has higher binary accuracy, whereas Spectral performs better on multiclass balanced accuracy. Reporting recall by training count makes the cost of either choice visible.
\label{end:body}

\clearpage
\pdfbookmark[0]{Impact statement}{statements}
\section*{Impact Statement}
This work concerns the choice of encoders and evaluation procedures. A change that improves an aggregate score can reduce recall for particular classes. When class counts reflect a real population or decisions have unequal costs, a benchmark preference can therefore disadvantage the people affected by a deployed system. Our role labels rotate and do not identify demographic groups. Content labels in the text sources, including health and hate-speech annotations, are dataset targets and cannot establish factual truth, harm or intent. We used existing datasets. We do not distribute original texts or restricted medical embeddings. A stored Kernel model retains support vectors and requires the same access controls as those training features.

\Needspace{16\baselineskip}
\pdfbookmark[0]{AI disclosure}{aideclaration}
\section*{AI Disclosure Statement}
We used Anthropic Claude and OpenAI GPT to review the literature, design the study, derive results, write and run experimental code, analyze data, prepare figures, and draft the manuscript. Both tools and Google Gemini assisted with critical review and revision. We checked proofs by independent derivation and verified results and figures against saved predictions and measurements.

\pdfbookmark[0]{References}{works}

\newpage
\appendix
\onecolumn

\section{Proofs and checks for class exclusion}
\label{app:theory}%
\pdfbookmark[0]{A. Proofs and checks for class exclusion}{nav.exclusion}%

\subsection{Frequency, class weights and the small-scale limit}
\label{app:frequency}
In the binary case two centered logits have slopes $w/2,-w/2$. Their penalty in Equation~(\ref{eq:probe}) is $\|w\|^2/4$. Multiplying the objective by two recovers the single-logit penalty $\|w\|^2/2$ and explains $\alpha_2=1/2$. For positive row weights and $t>0$, sublevel sets bound $W$ by the penalty and each $b_k-b_l$ by the loss on an example of class $l$. The centered optimum exists and is unique by strict convexity in slopes and, for fixed slopes, in centered intercepts.

\begin{lemma}[Weighted form of Theorem~\ref{thm:frequency}]\label{lem:weighted}
For fixed weights $\omega_i>0$, write $N_k=\sum_{i:y_i=k}\omega_i$, $N=\sum_kN_k$. The bound in Equation~(\ref{eq:frequency}) holds with $N_k,N_l$ in place of $n_k,n_l$. With weighted class means $\nu_k^\omega$ and overall mean $\bar z^\omega$, at each fixed $x$,
\[
 g_k(x)-g_l(x)=\log(N_k/N_l)+t\big[N_k(\nu_k^\omega-\bar z^\omega)-N_l(\nu_l^\omega-\bar z^\omega)\big]^\top(x-\bar z^\omega)+O(t^2)
 \quad(t\downarrow0).
\]
\end{lemma}
\begin{proof}
Let $P=(p_{ik})$ be the fitted training probabilities. Stationarity gives $\sum_i\omega_i p_{ik}=N_k$ and
$w_k=t N_k(\nu_k^\omega-\sum_i\omega_i p_{ik}z_i/N_k)$. Both means are in the training convex hull, so $\|w_k\|\le t N_kD$. Since $N_k/N_l$ averages $\exp(g_k(z_i)-g_l(z_i))$ with weights $\omega_i p_{il}/N_l$, its log lies between the extreme training contrasts. Moving to $x$ proves the bound.

Expand the softmax at $g(\bar z^\omega)$. The linear term in $W(z_i-\bar z^\omega)$ averages to zero and the second derivatives are bounded. Hence the probabilities there are $N_k/N+O(t^2)$. Taking log ratios and inserting $p_{ik}=N_k/N+O(t)$ in the slope equation gives the expansion. With unit weights $\bar z^\omega=0$, so strict comparisons among tied maximal counts reduce to $\nu_k^\top x$. With Base weights all $N_k=n/K$.
\end{proof}

\subsection{A uniform exclusion over smaller scales}
\label{app:exclusion}
\begin{proof}[Proof of Theorem~\ref{thm:exclusion}]
Use unit weights. Write $\pi_k=n_k/n$, $\Pi=\1\pi^\top$, $S=ZZ^\top$, and $U=P-\Pi$ for the centered matrix of fitted training probabilities at coefficient $t'$. Both the row and column sums of $U$ vanish, the latter by intercept stationarity. Slope stationarity yields $W=t'(G-U)^\top Z$.

\emph{A ball for $U$.} For two strictly positive probability vectors $p,q$, set $v=p-q$. Along the segment $p_a=q+av$,
\[
 \langle v,\log p-\log q\rangle
 =\int_0^1\sum_j\frac{v_j^2}{(p_a)_j}\,da
 \ \ge\ \|v\|_1^2\ \ge\ 2\|v\|_2^2.
\]
The bounds use Cauchy--Schwarz and the equal masses of the positive and negative parts of $v$. Apply the inequality row by row. Log softmax differs from the logits by a row constant. Terms constant across observations or classes vanish against $U$, hence
\[
 2\|U\|_F^2
 \le \langle U,\log P-\log\Pi\rangle_F
 =t'\langle U,SG\rangle_F-t'\|Z^\top U\|_F^2 .
\]
Thus $\langle U,SG\rangle_F\ge0$ and $2\|U\|_F^2\le t\langle U,SG\rangle_F$. Completing the square gives $\|U-V\|_F\le \|V\|_F$ for the \emph{same} $V=tSG/4$ at every $0<t'\le t$. Write $f=g_k-g_l$. Then
\[
 f(x)-f(z_i)=t'h_i^\top(G-U)d_{kl}
 \le t'\big(h_i^\top(G-V)d_{kl}+\sqrt{2}\|h_i\|\|V\|_F\big)\le u_i .
\]
The positive part is needed when using the upper endpoint $t$ for the entire interval.

\emph{Averaging with unknown weights.} Set $s_i=p_{ik}+p_{il}$, $m=n_k+n_l$ and $\sigma(a)=(1+e^{-a})^{-1}$. We have $0<s_i\le1$, $\sum_i s_i=m$, and $p_{ik}=s_i\sigma(f(z_i))$. Consequently $\sum_i s_i u_i/m\le B_{kl}(x)$ since putting unit mass on the $m$ largest values maximizes the sum under these constraints. Suppose $f(x)>b=B_{kl}(x)-\log(n_l/n_k)$ with $b<0$. Then $f(z_i)>b-u_i$. The sigmoid is increasing everywhere and convex on the negative half-line, which contains every $b-u_i$. Thus
\[
 \frac{n_k}{m}
 =\sum_i\frac{s_i}{m}\sigma(f(z_i))
 >\sum_i\frac{s_i}{m}\sigma(b-u_i)
 \ge \sigma\left(b-\sum_i\frac{s_i}{m}u_i\right)
 \ge \sigma\big(-\log(n_l/n_k)\big)=\frac{n_k}{m}.
\]
This contradiction proves the claim. Convexity is used only at the negative lower bounds, regardless of the signs of the fitted logits.
\end{proof}

\subsection{Exclusion on the observed supports}
\label{app:coverage}
On unlabeled queries $T$, the test is $R_k=\max_{x\in T}\min_{l:n_l>n_k} B_{kl}(x)/\log(n_l/n_k)<1$. The rival can vary. The diameter test uses $t(n_k+n_l)D R_x$ for $B_{kl}(x)$. We compare exact exclusions at $C\le1$ with Official's numerical winners at $C=1$.

\begin{table}[!htb]
\centering
\caption{Legal tasks, first draw. Absent counts encoders never predicting class $k$. Diameter and New count whole-set exclusions by Theorems~\ref{thm:frequency} and~\ref{thm:exclusion}. The last columns count query--encoder pairs.}
\label{tab:exclude}
\small
\begin{tabular}{lrr rrr rr}
\toprule
 & & &\multicolumn{3}{c}{Encoders (of 24)}&\multicolumn{2}{c}{Individual comparisons}\\
\cmidrule(lr){4-6}\cmidrule(lr){7-8}
Task & $K$ & $n_k$ & Absent & Diameter & New & Excluded & Total\\
\midrule
CorporateLobbying & 2 & 3 & 19 & 1 & 19 & 9,693 & 11,760\\
MAUD & 9 & 2 & 20 & 0 & 9 & 18,315 & 34,440\\
MAUD & 9 & 6 & 11 & 0 & 1 & 8,534 & 34,440\\
\bottomrule
\end{tabular}
\end{table}

We derived the bound on CorporateLobbying. The other seven MAUD classes have eight examples each. Two of 1,435 queries enter $T$ but have an unseen, ineligible label. All 36,542 exclusions agree with stored predictions.

\paragraph{Numerical check of Figure~\ref{fig:exclusion}.}
Let $Y$ be one-hot labels, $Q$ an orthonormal basis of $\1^\perp$ in class space, $b$ in this basis and $P=\operatorname{softmax}(AQ^\top)$ rowwise. For all 48 fits, double-precision damped Newton steps reduced the joint residual norm of $A-tZZ^\top(Y-P)Q-\1 b^\top=0$ and $\1^\top(P-Y)Q=0$ below $10^{-10}$. Winners changed on 0 of 11,760 CorporateLobbying and 93 of 34,440 MAUD predictions (shared across both rows). No absence changed.

\begin{table}[!htb]
\centering
\caption{Text, unequal counts. Absent and Cert.\ count observed and certified full-draw absences. The column \emph{Of true} counts exclusions on queries labeled $k$. Wins and Hits count all and correct predictions of $k$. Queries recur. Source coverage differs by encoder.}
\label{tab:textexclude}
\small\setlength{\tabcolsep}{3.3pt}
\begin{tabular}{@{}rclrrrrrrrrr@{}}
\toprule
$n_k$ & $K$ & Encoder & Draws & Absent & Cert. & Queries & Ruled out & True & Of true & Wins & Hits \\
\midrule
2 & 2 & E5 & 400 & 400 & 400 & 256,000 & 256,000 & 128,000 & 128,000 & 0 & 0 \\
2 & 2 & MiniLM & 300 & 300 & 300 & 192,000 & 192,000 & 96,000 & 96,000 & 0 & 0 \\
\midrule
2 & $>2$ & E5 & 1,200 & 1,200 & 1,200 & 681,100 & 681,100 & 163,158 & 163,158 & 0 & 0 \\
2 & $>2$ & MiniLM & 700 & 699 & 0 & 377,300 & 47,836 & 82,377 & 13,828 & 1 & 1 \\
\midrule
6 & $>2$ & E5 & 1,200 & 1,050 & 206 & 681,100 & 534,497 & 162,103 & 113,140 & 819 & 755 \\
6 & $>2$ & MiniLM & 700 & 2 & 0 & 377,300 & 0 & 82,161 & 0 & 20,887 & 9,893 \\
\bottomrule
\end{tabular}

\end{table}

We computed masks after seeing hit counts but before reopening predictions or test labels. All 1,711,433 exclusions held. The diameter test certified no full draw. On 700 matched draws from seven sources, $R_k$ for the two-example class was $\le0.663$ for E5 and $\ge1.066$ for MiniLM. In 465 of 699 misses MiniLM certified no query.

\subsection{Predictions when all class counts are equal}
\label{app:limits}
Let $\Sigma=Z^\top Z/n$ and stack class means in $M$. With $m$ rows per class, Lemma~\ref{lem:weighted} gives $b=O(t^2)$ and $W=O(t)$. Thus $P=\1\1^\top/K+ZW^\top/K+O(t^2)$. Slope stationarity gives $W=tm(M-W\Sigma)+O(t^3)=tmM-t^2m^2M\Sigma+O(t^3)$, so the relative scale of the first correction is $x_1=tm\lambda_1$, with $\lambda_1$ the largest eigenvalue of $\Sigma$.

For separable data, take a minimum-norm unit-margin solution $(W_*,b_*)$ penalizing only slopes \citep{rosset2003}. Evaluating the objective at $(\log t)(W_*,b_*)$ bounds its optimum by $\|W_*\|_F^2\log^2(t)/2+n(K-1)$. Thus each optimal margin is at least $\log t-2\log\log t-O(1)$ since a margin $h$ costs at least $t\log(1+e^{-h})$. After division by $\log t$, slopes and centered intercepts stay bounded (use a row of each class). Every limit point is feasible with minimum norm. Slopes are unique. Common strict winners at all limits imply eventual agreement.

Among the first three draws per encoder and task, \EqDraws{} had equal class counts. At $x_1<0.1$, median agreement between Official and the rule maximizing $\nu_k^\top x$ was \EqEngLow\% on English text and \EqAudLow\% on audio. At $x_1\ge100$, median agreement with the maximum-margin fit was \EqEngHigh\% and \EqAudHigh\%, respectively.

We used Crammer--Singer LinearSVC (initial $C=10^4$, intercept scaling 10, tolerance $10^{-4}$). For $[Z,\1]$ of full row rank, we raised $C$ tenfold until the minimum margin reached $0.999$ or $C$ reached $10^8$. The margin criterion held in \EqPass{} fits (\EqRate\%). On the first draw of \EqPairs{} small English encoder--task pairs, predictions agreed with a free-intercept quadratic program at least \EqQpFloor\% of the time for every pair.

\clearpage
\section{Boundary shifts and corrected centroids}
\label{app:offset}
\pdfbookmark[0]{B. Boundary shifts and corrected centroids}{nav.offset}%
\subsection{Estimation error and the direction of the shift}
\label{app:signal}
Let $M_0,\widehat M$ contain the population and sample means in raw units. Let $P$ project orthogonally off $D_n\1$. For independent rows with class covariances $\Sigma_k$, the errors of different sample means have zero cross moments and expected squared norms $\tr\Sigma_k/n_k$. Consequently
\begin{equation}
 \mathbb E[P D_n\widehat M\widehat M^\top D_n P]
 =P D_n M_0M_0^\top D_n P+P\operatorname{diag}(\tr\Sigma_k)P .
 \label{eq:noisegram}
\end{equation}
Equal traces give isotropic noise on this subspace. Dividing the observed eigenvalues and variance estimate by the same $s^2$ preserves their ratio. The identity precedes this random normalization and does not determine $\gamma$.

\paragraph{Sign of the binary slope in Proposition~\ref{prop:binary}.}
Let $R$ have rows $(z_i-\nu_{y_i})^\top$ and write $\sigma$ for the sigmoid. For Base, intercept stationarity equates the two class averages of the probability of the wrong label. Call their common value $a>0$. Separate each row into its class mean and deviation in the single-logit slope equation at $C_0=1$. For the deviations subtract the probability at the class mean, which sums against them to zero. Using the secant slopes of $\sigma$ (the derivative at coincidence) gives
\begin{equation}
 (I+R^\top\Lambda R)w=(n/2)a d,\qquad
 \Lambda_{ii}=\frac{n}{2n_{y_i}}\frac{\sigma(f(z_i))-\sigma(f(\nu_{y_i}))}{f(z_i)-f(\nu_{y_i})}
 \in (0,n/(8n_{y_i})] ,
 \label{eq:slope}
\end{equation}
where $\Lambda$ is diagonal. Positive definiteness gives $A>0$ if $q>0$. At $b=-\|Rw\|_\infty$, the fitted probability of $L$ averaged with equal class weights is at most $[\sigma(A)+\sigma(-A)]/2=1/2$. At $b=\|Rw\|_\infty$ it is at least $1/2$. Monotonicity gives $|b|\le\|Rw\|_\infty$.

\paragraph{A reversal at finite sample size.}\label{app:reversal}
Take two rows $1\pm h$ versus six at $-1$, $h>0$. Here $v/q=h^2/4$, so the corrected intercept is $Ah^2/15$ for small $h$. The Base intercept solves
$[\sigma(A+b+Ah)+\sigma(A+b-Ah)]/2+\sigma(-A+b)=1$.
At $h=0$ the spread squared is $3/4$ and Equation~(\ref{eq:slope}) gives $A_0=(32/3)\sigma(-A_0)>1$. By continuity $A\to A_0$. Taylor expansion using $\sigma''(A)/\sigma'(A)=-\tanh(A/2)$ gives
$b=A^2\tanh(A/2)h^2/4+o(h^2)>Ah^2/15$.
Thus the intercept can move against $L$. Conversely, for $h>\sqrt{12}$, Pooled puts the sample center of $H$ on the $L$ side since $\tau rv/q=h^2/12>1$. Spectral keeps its score difference there below zero.

\subsection{Proof of Theorem~\ref{thm:window}}
\label{app:limitproof}
Draw the fixed support and a fresh query independently from the two class-conditional laws. Let $\xi$ be a row minus its population class mean and $\Delta$ the population mean of $L$ minus that of $H$. In addition to the trace and separation limits in Section~\ref{sec:window}, assume, for $i=L,H$,
\[
 (\|\xi\|^2-\tr\Sigma_i)/p\xrightarrow{\mathsf P}0,\qquad
 \tr(\Sigma_i^2)+\Delta^\top\Sigma_i\Delta=o(p^2).
\]
Write $d_0,m_0,q_0,v_0$ for $d,m,q,v$ in raw units. Cross products of independent errors are $o_{\mathsf P}(p)$ because their second moments are $\tr(\Sigma_i\Sigma_j)=o(p^2)$ by Cauchy--Schwarz. The same order holds for $\xi^\top\Delta$. Expanding the finitely many inner products gives, in probability,
\[
 \frac{q_0}p\to h_0=\beta+u+v_H,\qquad \frac{v_0}p\to\frac{\rho+1}2,\qquad
 \frac{s^2}p\to T_0=\left(1-\frac1n\right)\frac{n_L\rho+n_H}{n}+\frac{n_Ln_H}{n^2}\beta>0 .
\]
For a row of class $i$, both $\xi^\top\bar\xi_i/p$ and $\|\bar\xi_i\|^2/p$ approach the same limit as $\tr(\Sigma_i)/(n_i p)$, where $\bar\xi_i$ is its class mean error. Subtracting these terms gives $Rd=o_{\mathsf P}(1)$, and $\|R\|_{\rm op}=O_{\mathsf P}(1)$ since the number of rows is fixed. With $B=R^\top\Lambda R$, the identity $(I+B)^{-1}d-d=-(I+B)^{-1}Bd$ and the inverse norm bound of one give $w=(n/2)a d+o_{\mathsf P}(1)$ in Equation~(\ref{eq:slope}), so $Rw=o_{\mathsf P}(1)$. Therefore $b=o_{\mathsf P}(1)$, $a=\sigma(-A)+o_{\mathsf P}(1)$ and $A$ converges to the unique positive root of $A_0=nh_0\sigma(-A_0)/(4T_0)$.

Scale the contrast by $q_0/(pA)$. As $w/A=2d/q+o_{\mathsf P}(1)$ and $\|X-m_0\|/s=O_{\mathsf P}(1)$, the scaled slope term for a raw query $X$ is $2d_0^\top(X-m_0)/p+o_{\mathsf P}(1)$. This difference of squared distances tends to $s_i\beta-u+v_H$ for $s_L=1,s_H=-1$. The scaled intercept tends to $c\min(h_0,H_0)$.

Pooled adds $(1/n_L-1/n_H)v_0/p\to\tau H_0$ to the scaled distance contrast, leaving bias $u-v_H-\tau H_0=r(\rho-1)/2$. Using each class's own variance estimate instead (\emph{Separate}) cancels $u-v_H$ in the limit \citep{chan2009,aoshima2014}. In all cases the signed margin tends to $\beta-s_i B$. For a nonzero limit the probability of a sign error vanishes. Applying Markov's inequality to this probability conditional on the support gives the claim.\hfill$\square$

\clearpage
\subsection{Where the effect reverses}
\label{app:crossing}
Write $a=1/n_L$, $b=1/n_H$, $D=a\rho-b$ and $J=a\rho+b$. Both margins $\beta\mp B_c$ increase strictly in $\beta$ since $0\le c<1$. Solving the two inequalities gives the threshold for recovering both classes,
\[
 t_c=\max\left\{0,\frac{D-cJ}{1+c},D-cH_0,
                \min\left(\frac{cJ-D}{1-c},cH_0-D\right)\right\}.
\]
\begin{corollary}[When the intermediate correction wins]\label{cor:crossing}
For $2\le n_L<n_H$, $0<\gamma<1$ and $c=\gamma\tau$, Spectral requires less signal than Base exactly above $\rho_*$ and less than Pooled exactly below $\rho_P$, where
\[
 \rho_*=\min\left\{\frac{b}{a(1-c)},\frac{4b+\gamma(a-b)}{4a-\gamma(a-b)}\right\}
 <\rho_P=\frac{2-(1-\gamma)\tau}{2+(1-\gamma)\tau}.
\]
\end{corollary}
\begin{proof}
At the Base threshold $|D|$, if $D\le0$ the correction reduces the zero margin for $H$. If $D>0$ it makes the $L$ margin positive. The $H$ margin becomes $\max\{2a(1-c)\rho-2b,2D-cH_0\}$. The two lines increase strictly from negative values at $\rho=b/a$. The first zero gives $\rho_*$.

Write $P=\tau H_0$. At the Pooled threshold $|D-P|=r|\rho-1|/2$, we have $|D-P|+J\ge H_0$, so Spectral adds $\gamma P$. For $\rho\ge1$ its $L$ margin is $-(1-\gamma)P$. For $\rho<1$ the $H$ margin is $(1-\gamma)P$ and the $L$ margin is $(1+\gamma)P-2D$, positive exactly below $\rho_P$. The second term defining $\rho_*$ equals the expression for $\rho_P$ with $1-\gamma$ replaced by $2-\gamma$, proving the strict ordering.
\end{proof}

\paragraph{Effect of the cap.}
For two and six examples take $\beta=1/60$. At $\rho=3/4$ and $17/20$, respectively, $(D,P,\text{Spectral adjustment})$ in units of $1/600$ equals $(125,175,134)$ and $(155,185,146)$. Both residual biases have magnitude $9/600<\beta$. A constant multiple $\lambda P$ would need $\lambda<27/35$ in the first case and $\lambda>29/37$ in the second to make both margins positive.

\subsection{Comparison with corrected centroids}
\label{app:centroid}
For scores $-\|x-\nu_j\|^2$, \emph{Discount} adds $\gamma v/n_j$. To isolate the cap in Equation~(\ref{eq:shrink}), center $M$ at the training mean and put
\[
 G=MM^\top,\qquad E=\gamma D_n^{-1}U\operatorname{diag}(\min(h_r,v))U^\top D_n^{-1},\qquad
 Q_{ij}=(e_i-e_j)^\top(G-E)(e_i-e_j),
\]
where $e_i$ is a coordinate vector. \emph{Cap} adds $E_{jj}$. When every contrast eigenvalue is at least $v$, $E=\gamma v(D_n^{-2}-\1\1^\top/n)$, giving Discount up to a common constant. Otherwise the adjustment depends on the geometry.

Up to row constants $J_{ij}=2G_{ij}-G_{jj}$. Thus Equation~(\ref{eq:shrink}) subtracts $2E$ and $a_{ij}=Q_{ij}+E_{jj}-E_{ii}$. Cap attains the optimum $t=\min_{i\ne j} Q_{ij}$ in Equation~(\ref{eq:cycle}) because the two directions of a minimizing pair average to $t$. The shortest path from $i$ to $j$ under lengths $a_{ij}-t$ therefore has length $E_{jj}-E_{ii}$ plus its distance under $Q_{ij}-t$. Averaging adds the mean distance to each destination to Cap, up to centering (\emph{Cap + paths}). For two classes all such distances vanish. Since $E\preceq \gamma G$, $Q_{ij}\ge(1-\gamma)\|\nu_i-\nu_j\|^2$. This guarantee concerns the adjusted table $T$. It need not hold at the original centers for more than two classes.

\begin{table}[!htb]
\centering
\caption{Distance controls added after scoring. Scores (\%) on the 16 evaluation sources. Low and High give recall at the extreme counts. The first six rows use centroid scores, the last two share a logistic fit. Dashes mark comparisons confined to unequal counts.}
\label{tab:centroids}
\small\setlength{\tabcolsep}{5.5pt}
\begin{tabular*}{\linewidth}{@{\extracolsep{\fill}}lrrrrrrrrrr@{}}
\toprule
& \multicolumn{4}{c}{All, unequal} & \multicolumn{2}{c}{Binary, unequal} & \multicolumn{2}{c}{Multi, unequal} & \multicolumn{2}{c}{All, equal}\\
\cmidrule(lr){2-5}\cmidrule(lr){6-7}\cmidrule(lr){8-9}\cmidrule(l){10-11}
Method & Acc. & BA & Low & High & Acc. & BA & Acc. & BA & Acc. & BA\\
\midrule
Centroid & $45.73$ & $46.41$ & $6.22$ & $70.92$ & $54.14$ & $54.10$ & $42.92$ & $43.84$ & $54.72$ & $55.62$ \\
Pooled & $50.52$ & $51.42$ & $54.25$ & $50.24$ & $67.24$ & $66.98$ & $44.94$ & $46.23$ & $54.72$ & $55.62$ \\
Separate & $50.06$ & $50.70$ & $54.39$ & $49.27$ & $66.31$ & $66.22$ & $44.65$ & $45.52$ & $54.69$ & $55.48$ \\
Discount & $50.67$ & $51.54$ & $40.50$ & $57.82$ & $66.29$ & $66.06$ & $45.47$ & $46.69$ & -- & -- \\
Cap & $50.78$ & $51.60$ & $37.07$ & $59.53$ & $66.18$ & $65.96$ & $45.65$ & $46.81$ & -- & -- \\
Cap + paths & $50.66$ & $51.80$ & $41.58$ & $58.40$ & $66.18$ & $65.96$ & $45.49$ & $47.08$ & -- & -- \\
\midrule
Base & $46.32$ & $47.30$ & $10.16$ & $70.29$ & $54.05$ & $54.01$ & $43.75$ & $45.06$ & $54.87$ & $56.03$ \\
Spectral & $50.79$ & $51.92$ & $39.45$ & $59.30$ & $66.16$ & $65.94$ & $45.67$ & $47.24$ & $54.73$ & $55.95$ \\
\bottomrule
\end{tabular*}

\end{table}

\clearpage
\section{Benchmark comparisons and preregistration}
\label{app:benchmark}
\pdfbookmark[0]{C. Benchmark comparisons and preregistration}{nav.bench}%

\subsection{Measuring scale sensitivity}
\label{app:scale}
We use MTEB 2.27.1 draws \citep{mteb,mmteb,mieb} and scikit-learn logistic regression ($C=1$, tolerance $10^{-4}$, up to 100 iterations). We rescale one encoder per comparison across 16 overlapping panels. On twelve English tasks, $a=0.3,1,3,10$ gives E5 accuracies of $72.34,73.32,76.31,77.54\%$ and ranks of $8,7,4,3$.

Both probes in Figure~\ref{fig:gain} score the same rows after screening (Appendix~\ref{app:insample}). We average gains over draws, then records. For each record we square the mean spread over draws. The horizontal axis shows the median of these values. Ten pairs occur in both text suites.

The bill fits took 5 to 30 iterations. At tolerance $10^{-10}$ with up to 10,000 iterations in double precision, all 19 constant fits made identical predictions to their originals. On 1,210 first draws from legal text, SIB200 and UCF101 the mean absolute accuracy difference across the four multipliers was $0.13$ points. The tenfold comparison uses no numerical filter.

\subsection{A separate comparison of scale-invariant probes}
\label{app:oldmethod}
The preregistered probe, \emph{Frozen}, selects logistic regression or a distance rule on the training set. It is separate from the boundary shift in Section~\ref{sec:offset}. We chose \emph{Reduced} (PF2C) using image and audio results. It uses fewer fits and differs from Frozen by at most \PFmaxdiff{} accuracy points per panel. Only Frozen determines the original decisions.

Both methods remove near-constant coordinates and center the rest. Write $r_i$ for within-class residuals, $N=\max(n-K,1)$, $v_j=\sum_i r_{ij}^2/N$ and $\bar v$ for their mean over coordinates. Use regularized variances
\[
 p_j=(1-\lambda)v_j+\lambda\bar v,\qquad
 \lambda=\min\left(1,\frac{n\sum_j\widehat{\operatorname{Var}}_i(r_{ij}^2)}
 {N^2\sum_j(v_j-\bar v)^2}\right).
\]
When all $v_j$ coincide no shrinkage is needed. Replace negligible $p_j$ by the average total-sample variance of retained coordinates. Divide by $\sqrt{p_j}$, normalize rows and recenter to unit spread. The feature map uses all training labels once per support, including those used in internal validation. All test transformations use training statistics.

\subsection{Original tests and scoring}
\label{app:prereg}
\pdfbookmark[1]{Original tests and scoring}{nav.original}%
We recorded the design and decision rules internally before encoding, without an independent timestamp. The five panels allow up to eight examples per class for text, audio and video, and sixteen for images. We average gains over draws, tasks within each source family, families and encoders, weighting each level equally.

The manifest listed 21 CUAD tasks (20 in the summary) as one family. Moving joint audio--video tasks to a secondary panel removed two families after accounting for shared UCF101. Excluding multilabel VOC2007 left 27 of 30. Before running the affected tasks, we extended the cost cap to linear SVM above 400 classes and repeated sampling to reach ten draws per fold.

\begin{table}[!htb]
\centering
\caption{Frozen minus Official in points. We removed flagged training copies after the registered run. All original decisions stand. One-sided 95\% lower bounds reflect training draws. The last column gives the smallest accuracy gain across encoders.}
\label{tab:frozen}
\small\setlength{\tabcolsep}{3.5pt}
\begin{tabular*}{\linewidth}{@{\extracolsep{\fill}}lrrrrrrrr@{}}
\toprule
& \multicolumn{3}{c}{Evaluation set} & \multicolumn{2}{c}{Accuracy} & \multicolumn{2}{c}{Balanced accuracy} & Lowest model\\
\cmidrule(lr){2-4}\cmidrule(lr){5-6}\cmidrule(lr){7-8}
Panel & Encoders & Tasks & Families won & Gain & Lower bound & Gain & Lower bound & gain\\
\midrule
Legal & 24 & 43 & 4 / 11 & $+0.18$ & $+0.08$ & $+1.70$ & $+1.62$ & $-0.55$ \\
Multilingual & 15 & 11 & 5 / 11 & $+0.14$ & $-0.05$ & $-0.14$ & $-0.24$ & $-0.33$ \\
Image & 14 & 3 & 3 / 3 & $+2.32$ & $+2.28$ & $+2.42$ & $+2.36$ & $+0.14$ \\
Audio & 18 & 1 & 1 / 1 & $+5.68$ & $+5.65$ & $+6.12$ & $+6.08$ & $+0.36$ \\
Video & 12 & 1 & 1 / 1 & $+5.31$ & $+5.25$ & $+5.32$ & $+5.26$ & $+1.41$ \\
\bottomrule
\end{tabular*}

\end{table}

\paragraph{Detecting training copies.}
\label{app:insample}
We identify training rows by index or, for subsampled audio, one-to-one nearest matches within labels. Across splits we check text equality where possible. Otherwise two encoder families must find a training neighbor within relative squared distance $10^{-3}$. This proxy can miss or conflate cases. Excluding flagged rows for both probes changes the family mean from $+0.79633$ to $+0.79590$ without changing any signs on either metric.

\clearpage
\subsection{Why the panel and transfer tests disagree}
\label{app:comparisons}
\paragraph{Fixed panels.}
We fix encoders and test samples (up to 20,000 rows, 5,000 for video). Among 43 legal tasks only MAUD varies the training rows across draws. We resampled ten draw indices per task and fold jointly across models and probes (10,000 replicates, seed zero). We used the bootstrap standard deviation times $\sqrt{10/9}$ and Student's $t_9$. The tests are conditional and approximate.

Frozen met all three requirements in Table~\ref{tab:frozen}. To test for gains on at least four panels (C1a), double the fourth-smallest one-sided panel $p$ and cap at one \citep{benjamini2008}, giving $p=0.0106$. Every lower bound exceeds $-0.2$ points (C1b). No encoder shows a loss above one point at $5\%$ with Holm correction within panel (C1c). Individual tasks can still lose. Of 1,269 encoder--task pairs, 315 lose more than one point, all on text.

\begin{table}[!htb]
\centering
\caption{All 27 families. Frozen minus Official in points after removing flagged copies. Each family averages its tasks and models equally. Parentheses indicate task counts above one. The transfer test uses only accuracy.}
\label{tab:families}
\small\setlength{\tabcolsep}{4pt}
\begin{tabular*}{\linewidth}{@{\extracolsep{\fill}}lrr@{\hspace{1.8em}}lrr@{}}
\toprule
Legal & Acc. & BA & Multilingual & Acc. & BA\\
\midrule
CorporateLobbying & $+3.665$ & $+10.749$ & CzechSubjectivity & $-0.010$ & $-0.010$ \\
Definition & $-0.411$ & $-0.377$ & DadoEvalCoarse & $+2.009$ & $+0.587$ \\
FunctionOfDecisionSection & $+0.011$ & $-0.091$ & FilipinoHateSpeech & $-0.443$ & $-0.481$ \\
InternationalCitizenshipQuestions & $-1.115$ & $+0.002$ & FinToxicity & $+0.191$ & $-0.375$ \\
CUAD contracts (21) & $-0.260$ & $-0.260$ & GeorgianSentiment & $-0.466$ & $-0.466$ \\
LearnedHands questions (7) & $-0.216$ & $-0.216$ & IndicNLPNews & $+0.139$ & $+0.150$ \\
OPP-115 privacy policies (7) & $-1.074$ & $-1.067$ & IndicSentiment & $-0.142$ & $-0.137$ \\
MAUD & $+0.711$ & $+10.618$ & SardiStance & $-1.169$ & $-0.321$ \\
OralArgumentQuestionPurpose & $-0.054$ & $-0.118$ & ScandiSent & $-0.077$ & $-0.075$ \\
Overruling & $-0.455$ & $-0.350$ & UkrTweetToxicityBinary & $+0.099$ & $+0.099$ \\
UnfairTOS & $+1.143$ & $-0.143$ & WongnaiReviews & $+1.451$ & $-0.565$ \\
\midrule
Image & Acc. & BA & Audio and video & Acc. & BA\\
\midrule
Birdsnap & $+3.713$ & $+3.749$ & INatSounds & $+5.677$ & $+6.115$ \\
ImageNet-1k & $+2.121$ & $+2.140$ & VGGSound & $+5.311$ & $+5.323$ \\
UCF101 frames & $+1.140$ & $+1.367$ &  &  &  \\
\bottomrule
\end{tabular*}

\end{table}

\paragraph{Transfer across families.}
The mean accuracy gain is $0.796$ points. Its fifth percentile over 10,000 family bootstrap samples is $0.256$, meeting the first requirement of C2c. The second requires an independent fair-sign tail below $0.05$ (ignore ties within $10^{-9}$ points). We needed 19 wins and saw 14 ($p=0.50$). The median gain is $0.011$. All five non-text families improve and supply $84\%$ of the sum of gains. Across 15,420 text supports only the bills and MAUD have unequal counts. Both improve. Just seven of the other 20 text families improve, with a mean change across those 20 of $-0.042$ points. Subject matter also changes. A subsequent search on these outcomes won all 27 families. That exploratory result cannot establish transfer.

\paragraph{Influence of the bill task.}
\label{app:legal}
Frozen reaches $75.07\%$ on the bills, versus $75.06\%$ for class weighting alone. Removing this task takes the legal panel from $+0.177$ to $-0.172$ and C1a to $p=0.206$. Only this deletion among eleven reverses the sign. Weighting 319 distinct summaries equally cuts the task gain from $3.665$ to $1.445$ points and the panel mean to $-0.025$.

\paragraph{Other planned comparisons.}
C2a repeats C1a--b for BA and fails on multilingual text (lower bound $-0.239$). C2b uses five designated encoders per panel. One image encoder had appeared in development. The remaining four give a lower bound of $+1.142$ points. C3 requires a lower bound above $-0.2$ against 13 alternatives per panel. Of 65 comparisons, 55 pass with full and five with partial coverage. Tuned ridge on legal tasks is inconclusive. Four audio comparisons lack measurements.

\paragraph{Ranking with more labels.}
\label{app:rank}
For text, we fit the reference on one half of the test split and evaluated it on the other, then swapped halves. For other modalities, we trained on the union of saved draws for a single test split or on the remaining folds for cross-validation. Replacing Official with Reduced changed pairwise agreement with the reference ranking by \VbMainPoolDiff{} points (95\% interval \VbMainPoolLo{} to \VbMainPoolHi{}). We excluded reference ties, counted probe ties as half matches and weighted panels equally. The interval uses 2,000 joint resamples of 78 encoder IDs.

\clearpage
\section{The controlled text study}
\label{app:design}
\pdfbookmark[0]{D. Text study, inference and sensitivity}{nav.text}%
\subsection{How the sources and supports were chosen}
\label{app:roster}
The plan fixed the order, coverage, exclusions and groups of a convenience sample. After feature extraction we chose Spectral over Whitened by judgment using two earlier panels of 16 sources each. On those panels Whitened gained $0.009$ and $0.087$ accuracy points but lost $1.04$ and $0.91$ low-count recall points relative to Spectral. Before classification, we recorded the choice, software versions, draw indices and tests in an internal plan. The predictor received training labels and unlabeled queries. Query labels were in the archives and entered the scorer after predictions were saved. Internal digests allow consistency checks but cannot independently date the records.

\begin{table}[!htb]
\centering
\caption{Sources and all six primary effects. Enc.\ counts encoders. Pool and Test count retained examples. Own denotes a singleton. The final columns give accuracy (A) and BA (B) differences in points against Official (O), Reduced (P, recorded as PF2C) and Weighted (W). Average within each group before taking its minimum.}
\label{tab:roster}
\small\setlength{\tabcolsep}{3.7pt}
\begin{tabular}{@{}llrrrrrrrrrr@{}}
\toprule
Source & Group & $K$ & Enc. & Pool & Test & O/A & O/B & P/A & P/B & W/A & W/B \\
\midrule
BABE & Media & 2 & 2 & 240 & 640 & $+7.37$ & $+6.56$ & $+6.54$ & $+5.79$ & $+6.02$ & $+5.33$ \\
CEFR sentences & Own & 6 & 2 & 637 & 640 & $+2.42$ & $+3.54$ & $-1.42$ & $+1.41$ & $+1.31$ & $+0.28$ \\
B2W reviews & Own & 5 & 1 & 600 & 640 & $+6.16$ & $+5.74$ & $+2.97$ & $+1.64$ & $-1.28$ & $+0.11$ \\
Clickbait & Media & 2 & 2 & 240 & 640 & $+24.39$ & $+24.27$ & $+19.86$ & $+19.78$ & $+17.91$ & $+17.84$ \\
Exaggeration & Own & 4 & 2 & 100 & 563 & $+4.79$ & $+4.70$ & $+1.61$ & $+1.57$ & $+0.97$ & $+0.95$ \\
Implicit Hate & Social & 7 & 2 & 790 & 640 & $+3.00$ & $+3.39$ & $+1.65$ & $+1.63$ & $+0.10$ & $+0.25$ \\
PubHealth & Media & 4 & 2 & 480 & 640 & $+2.75$ & $+3.44$ & $+1.02$ & $+1.57$ & $+0.60$ & $+0.71$ \\
ColBERT humor & Media & 2 & 2 & 240 & 640 & $+20.59$ & $+20.65$ & $+18.04$ & $+18.09$ & $+16.51$ & $+16.55$ \\
Bank of England & Own & 4 & 2 & 403 & 150 & $+6.67$ & $+9.49$ & $+1.99$ & $+3.89$ & $+1.05$ & $+1.46$ \\
MATH subjects & Own & 7 & 2 & 840 & 500 & $+4.87$ & $+5.93$ & $+1.51$ & $+3.27$ & $+0.75$ & $+0.60$ \\
IndoNews & Own & 5 & 1 & 573 & 640 & $+23.42$ & $+24.73$ & $+7.78$ & $+8.41$ & $+2.37$ & $+2.75$ \\
PolEval & Social & 3 & 1 & 360 & 640 & $+8.62$ & $+6.71$ & $+2.04$ & $+2.36$ & $+0.79$ & $+1.28$ \\
Slovak sentiment & Social & 3 & 1 & 360 & 640 & $+8.48$ & $+12.03$ & $+2.82$ & $+3.67$ & $+2.03$ & $+2.39$ \\
Spooky authors & Own & 3 & 2 & 360 & 640 & $+9.55$ & $+10.17$ & $+3.63$ & $+4.05$ & $+2.54$ & $+2.77$ \\
Vietnamese news & Own & 4 & 1 & 480 & 478 & $+31.18$ & $+31.05$ & $+11.51$ & $+11.41$ & $+5.07$ & $+5.06$ \\
ChnSentiCorp & Own & 2 & 1 & 240 & 640 & $+12.28$ & $+12.27$ & $+9.03$ & $+9.02$ & $+7.70$ & $+7.68$ \\
\bottomrule
\end{tabular}

\end{table}

\paragraph{Splits.}
We used existing partitions where available. For B2W, IndoNews, Implicit Hate, humor and Spooky, a salted text hash assigned linked components, reserving one residue in five for test. The Czech propaganda candidate lacked five test components per class and was dropped without replacement. Test rows came first in seeded order, up to 640, then training rows up to 120 per class with a minimum of eight. MATH uses problem text to predict subject and PubHealth uses the claim alone. Media sources can share news, including negative humor examples. Social sources may share collection effects.

\paragraph{Separation.}
We linked normalized texts (NFKC, case folding and whitespace), identical truncated token inputs and available document or entity keys, including reviewer and product for B2W. We excluded conflicts and components matching the historical inventory, earlier sources or, for training, raw test rows. We kept one example per component. Two later overlap graphs used character shingles (Jaccard at least $0.8$ or high containment) and a wider template and passage match. For each graph we dropped test components touching training, kept one item per test component, or did both. These six filters removed 11, 28, 39, 130, 149 and 225 rows. All six filters preserve the group result. Unobserved overlap and common pretraining remain possible.

\paragraph{Encoders and draws.}
Use \texttt{multilingual-e5-small} with the query prefix \citep{wang2024me5} and, for English, \texttt{all-MiniLM-L6-v2} \citep{minilmcard}. Encode individually on CPU with fixed ONNX graphs, a 256-token cap, masked mean pooling and row normalization. All heads use the same float32 vectors promoted to double. For each draw $j=0,\ldots,99$, sample eight examples per class without replacement in random order. In sorted zero-based label order keep the first two for $j\bmod K$, the first six for $(j+1)\bmod K$ and all eight otherwise. The equal arm keeps all rows. Encoders share indices. Each arm evaluates 2,600 supports on 1,506,400 repeated appearances of 9,371 queries. This rotation need not cover every ordered class assignment. No support among the 16,980 historical positions has both $2\le K\le7$ and these unequal counts. MAUD has one class with two labels, one with six and seven with eight.

\clearpage
\subsection{From the source scores to a group decision}
\label{app:inference}
\pdfbookmark[1]{Group test and dependence}{nav.group}%
The primary comparison (A) uses accuracy and BA against Official, Weighted and Reduced. For each difference we average over draws, encoders within source, then sources within group. Media and social media contribute one group each and nine sources stand alone. Spectral wins nine groups. It trails Reduced in accuracy on reading difficulty and Weighted on Brazilian reviews. A group wins if the minimum over its endpoints exceeds $10^{-9}$ points. With independent group indicators of probabilities $p_g$ we test $G^{-1}\sum_g p_g\le1/2$. Repetition over supports could justify inference conditional on this roster. The sources were a convenience sample.

\begin{lemma}[Sharp upper tail for this null]\label{lem:group}
For $k>G/2$ put $m=G/2$. The largest possible probability of at least $k$ wins is
\[
 \max_{a,b}\Pr\{\operatorname{Binomial}(b,(m-a)/b)\ge k-a\},
 \qquad
 0\le a\le\lfloor m\rfloor,\quad
 \max(k-a,\lceil m-a\rceil)\le b\le G-a ,
\]
where $a,b$ are integers. For $k\le G/2$ the maximum is one.
\end{lemma}
\begin{proof}
By monotonicity one can use the full budget $m$. Of all maximizers choose one with the fewest probabilities in $(0,1)$. Hold the sum of two such probabilities fixed. Conditional on the other trials and then averaging, the tail is affine in their product. If the product coefficient is nonpositive, one can move to a boundary without decreasing the tail. If positive, the maximum requires the two probabilities to be equal. Hence all interior probabilities coincide. Enumerate $a$ certain successes and $b$ equal remaining nonzero probabilities. The omitted values with $a+b<k$ have zero tail. If $k\le m$, place probability one on $k$ trials.
\end{proof}
For $G=11,k=9$ the maximum is at $a=0,b=11$, giving $67/2048$. Under arbitrary dependence the bound $11/18$ follows by Markov and is attained by choosing nine random winners with that probability and none otherwise.

\begin{table}[!htb]
\centering
\caption{Contrasts in the internal plan for Spectral. A and C use unequal counts, D equal counts. W/L/T counts sources. Mean and Group weight sources and groups equally, respectively. Boot.\ is the fifth percentile over source resamples. Delete is the smallest source mean after deleting one group. Binary and Multi cover four and twelve sources. Effects are in points.}
\label{tab:tests}
\small\setlength{\tabcolsep}{4pt}
\begin{tabular}{@{}llllrrrrrr@{}}
\toprule
Set & Against & Metric & W/L/T & Mean & Group & Boot. & Delete & Binary & Multi \\
\midrule
A & Official & Acc. & 16/0/0 & $+11.034$ & $+11.075$ & $+7.618$ & $+9.691$ & $+16.157$ & $+9.326$ \\
A & Official & BA & 16/0/0 & $+11.542$ & $+11.703$ & $+8.137$ & $+10.242$ & $+15.939$ & $+10.077$ \\
A & PF2C & Acc. & 15/1/0 & $+5.662$ & $+4.741$ & $+3.311$ & $+3.761$ & $+13.370$ & $+3.093$ \\
A & PF2C & BA & 16/0/0 & $+6.097$ & $+5.321$ & $+3.878$ & $+4.360$ & $+13.173$ & $+3.739$ \\
A & Weighted & Acc. & 15/1/0 & $+4.026$ & $+2.882$ & $+1.936$ & $+1.949$ & $+12.032$ & $+1.357$ \\
A & Weighted & BA & 16/0/0 & $+4.126$ & $+3.006$ & $+2.083$ & $+2.131$ & $+11.852$ & $+1.550$ \\
\midrule
C & Base & Acc. & 16/0/0 & $+4.472$ & $+3.440$ & $+2.380$ & $+2.538$ & $+12.104$ & $+1.927$ \\
C & Base & BA & 16/0/0 & $+4.620$ & $+3.653$ & $+2.572$ & $+2.772$ & $+11.924$ & $+2.185$ \\
C & Standard & Acc. & 16/0/0 & $+4.469$ & $+3.438$ & $+2.378$ & $+2.537$ & $+12.098$ & $+1.926$ \\
C & Standard & BA & 16/0/0 & $+4.615$ & $+3.647$ & $+2.567$ & $+2.768$ & $+11.917$ & $+2.181$ \\
\midrule
D & Kernel & Acc. & 4/12/0 & $-0.184$ & $-0.225$ & $-0.318$ & $-0.249$ & $-0.198$ & $-0.179$ \\
D & Kernel & BA & 4/12/0 & $-0.177$ & $-0.193$ & $-0.267$ & $-0.205$ & $-0.215$ & $-0.164$ \\
\bottomrule
\end{tabular}

\end{table}

\paragraph{Other requirements.}
Each endpoint needs a positive source mean, a one-sided fair-sign tail below $0.05$ across sources (omit ties within $10^{-9}$ points), and positive Boot.\ and Delete values. We resample 16 sources with replacement 50,000 times (NumPy default generator, seed zero, linear quantile interpolation). These checks only veto a result, assigning $p=1$. After A passes at $0.05$, Holm applies to C and D. C gives $2/2048$ after adjustment. D fails. Set B applied only if we chose Whitened, the alternative described below.

\paragraph{Dependence and selection.}
\label{app:choice}
Of 55 mergers of two groups, recomputing means over member sources gives 39 cases with 8 wins, 15 with 9 and one with 10. The corresponding tails are $56,11,1$ divided by 1,024. With equal group weights the accuracy gain over Weighted ranges from $2.35$ to $3.24$ points. The mergers have no assigned probabilities. The 11 group means against Weighted have median $1.31$ accuracy points. For a hypothetical choice between two methods \emph{after} scoring, the union bound doubles $67/2048$. Complementary fair win indicators within each group, independent across groups, attain this bound for the win count. It need not be sharp after the vetoes.

\clearpage
\subsection{Comparison rules}
\label{app:kernel}
\pdfbookmark[1]{Comparison rules, recall and cost}{nav.sensitivity}%
\paragraph{Matched fits.}
Weighted uses raw features and class weights $n/(Kn_i)$ with a 1,000-iteration cap. Standard also centers and scales. Base tightens tolerance to $10^{-10}$ with a 2,000-iteration cap. Base and Spectral share the fitted object. Ties follow sorted label order.

\paragraph{Other comparison heads.}
For the kernel rules we use fresh notation. Let $Y$ be one-hot, $P=Y\operatorname{diag}(1/n_i)$, $H=I-PY^\top$. Kernel normalizes vectors to unit length, keeping zeros, and uses a Gaussian kernel $\exp(-\|u-u'\|^2/(2D))$ with $D$ the mean squared distance over ordered support pairs including the diagonal. Center with the training distribution and scale to unit mean training diagonal. Write $G,g,d_x$ for the resulting training Gram, query column and query self-kernel. With equal counts $m$, define
\[
 A=H(I+HGH)^{-1}H,\quad J=G-GAG,\quad d_i=A_{ii}m/(m-1),\quad
 v_k=\frac1{m-1}\sum_{i:y_i=k}(HJH)_{ii}/d_i .
\]
For $a_k=\max(0,(P^\top JP)_{kk})$ and $V_k=(1+1/n)\max(0.75\bar v+0.25v_k,\bar v/16)+a_k/4$ with $\bar v$ the class mean of $v_k$, maximize
$([g^\top(I-AG)P]_k-\max(0,d_x-g^\top A g)-a_k/4)/V_k-\log V_k$.
Whitened uses a linear kernel on standardized features and applies the logistic correction in the resulting coordinates. The evidence guide specifies its variance estimate.

\subsection{Sources of the gain and computational cost}
\label{app:switch}
For binary draws let $a,b$ count corrected and lost hits and $N_L,N_H$ the test counts. All switches went to $L$, so gains have signs $a-b$ for accuracy and $aN_H-bN_L$ for BA by Equation~(\ref{eq:band}). Scoring only the two extreme counts, Base and Spectral tie at weight $-H/(L-H)=27.3\%$ on the least sampled class for mean recall changes $L,H$.

\paragraph{Text tasks in Figure~\ref{fig:window}.}
\label{app:reference}
Use training examples outside each binary support. For each class $k$ let $m_k,\bar z_k,V_k$ be their count, mean and unbiased sample covariance trace. Estimate $\rho$ by $V_L/V_H$ and $\beta$ by $(\|\bar z_L-\bar z_H\|^2-V_L/m_L-V_H/m_H)/V_H$. Each circle gives the two medians for one source, encoder and assignment of counts. The 50 draws per circle reuse the same training pool.

The estimated noise ratios range from $0.883$ to $1.135$. Spectral has the lowest threshold in 100 of 700 draws. In all 100 the signal estimate also exceeds the Pooled threshold. In 325 draws it clears only the Pooled threshold, in 275 more it clears both. Neither rule attains perfect recall for both classes in any draw. These limits locate possible reversals but do not predict finite recall. The cap binds in 170 draws. Pooled never passes the sample center of $H$ (largest fraction $0.779$).

\begin{table}[!htb]
\centering
\caption{Retrospective BA gains for Spectral over Pooled, in points. Wins count sources with higher BA. For each training count, sum the recall changes of its classes and divide by $K$ before averaging. The last two columns compare Spectral with Cap. The two development panels informed method selection.}
\label{tab:roles}
\small\setlength{\tabcolsep}{3pt}
\begin{tabular*}{\linewidth}{@{\extracolsep{\fill}}lrrrrrrrrr@{}}
\toprule
& \multicolumn{2}{c}{Binary} & \multicolumn{7}{c}{Multiclass}\\
\cmidrule(lr){2-3}\cmidrule(l){4-10}
Panel & Wins & Gain & Wins & Two & Six & Eight & Gain & Gain vs.\ Cap & Wins vs.\ Cap\\
\midrule
Development 1 & 0/4 & $-0.417$ & 12/12 & $-4.250$ & $+1.676$ & $+3.634$ & $+1.061$ & $+0.450$ & 12/12 \\
Development 2 & 1/6 & $-0.437$ & 10/10 & $-4.512$ & $+1.952$ & $+3.620$ & $+1.061$ & $+0.532$ & 10/10 \\
\midrule
Evaluation & 0/4 & $-1.044$ & 12/12 & $-3.566$ & $+1.076$ & $+3.507$ & $+1.017$ & $+0.437$ & 12/12 \\
\bottomrule
\end{tabular*}

\end{table}

In all 34 multiclass sources in Table~\ref{tab:roles} the contributions of the two- and six-example classes sum to a loss. Including the eight-example classes reverses its sign every time. On the four binary evaluation sources, Discount alone accounts for $0.924$ points of the $1.044$ BA loss relative to Pooled (Table~\ref{tab:centroids}).

On the ten sources shared by both encoders, all six mean gains in test A are positive for each encoder. Against Pooled, Spectral trails by $0.12$ accuracy points and leads by $0.48$ BA points on those sources.

\paragraph{Cost on development inputs.}
\label{app:cost}
After scoring, we combined Spectral for unequal counts with Kernel for equal counts. On one Apple M4 CPU thread, fitting and predicting a batch took $0.402$--$0.761$ times as much CPU time as Official, excluding encoding. For each allocation, library version and input precision, we report the median paired ratio over 104 inputs after warm-up and interleaving. In separate Linux tests with double-precision inputs, the median size of arrays retained after fitting was 6.04 KiB for Spectral and 78.30 KiB for Kernel. Official retained 9.05 KiB under either allocation.

\clearpage
\section{Reallocating a fixed number of labels}
\label{app:budget}
\pdfbookmark[0]{E. Fixed-budget validation}{nav.budget}%

\paragraph{New inputs.}
We excluded MapTask before encoding because conversation identifiers were missing. The 25 remaining sources yield 7,398 training candidates and 11,304 test cases. We kept up to six classes by training frequency, each with at least 20 training and six test cases. We used \href{https://huggingface.co/sentence-transformers/paraphrase-albert-small-v2}{\texttt{paraphrase-albert-small-v2}} and \href{https://huggingface.co/sentence-transformers/msmarco-distilbert-base-v4}{\texttt{msmarco-distilbert-base-v4}}, averaging up to 100 token vectors and scaling to unit length.

\paragraph{Matched comparisons.}
We recorded the rules, tests and samples in a private repository before encoding and saved predictions before scoring. We kept the $0.8$ discount and applied Spectral even at equal counts. On each of 120 draws per source we randomly ordered the training pool for each class. A count of $n$ takes the first $n$ examples for every method and encoder. Each class occupies every position equally often. In the first block the high split follows Section~\ref{sec:main}. With 24 labels, high means $(4,8,12)$, $(3,5,7,9)$, $(2,3,5,7,7)$ and $(2,2,4,4,6,6)$ for $K=3,4,5,6$ respectively.

\begin{table}[!htb]
\centering
\caption{Balanced accuracy (\%) at fixed label budgets. Average over draws, then encoders, then sources. The last column counts sources where Spectral beats both Pooled and Cap. High and Even mark the most and least uneven splits.}
\label{tab:budget}
\small\setlength{\tabcolsep}{3pt}
\begin{tabular*}{\linewidth}{@{\extracolsep{\fill}}lllrrrrrrr@{}}
\toprule
Tasks & Labels & Split & Official & Weighted & Base & Pooled & Cap & Spectral & Both\\
\midrule
Multiclass & $8(K-1)$ & High & 38.83 & 42.54 & 42.51 & 42.17 & 42.91 & 43.32 & 12/14 \\
 &  & Middle & 39.53 & 43.95 & 43.98 & 43.54 & 43.74 & 44.12 & 11/14 \\
 &  & Even & 43.40 & 44.33 & 44.41 & 43.88 & 43.94 & 44.26 & 10/14 \\
\addlinespace[2pt]
 & 24 & High & 30.81 & 40.19 & 40.11 & 40.33 & 40.80 & 41.10 & 13/14 \\
 &  & Middle & 34.49 & 41.48 & 41.52 & 41.28 & 41.45 & 41.73 & 12/14 \\
 &  & Even & 41.96 & 41.98 & 42.04 & 41.63 & 41.73 & 41.88 & 9/14 \\
\midrule
Binary & 8 & 2/6 & 50.00 & 50.66 & 50.66 & 52.85 & 52.58 & 52.57 & 0/11 \\
 &  & 3/5 & 50.00 & 52.33 & 52.32 & 53.24 & 53.17 & 53.16 & 0/11 \\
 &  & 4/4 & 53.40 & 53.40 & 53.40 & 53.39 & 53.39 & 53.41 & 7/11 \\
\addlinespace[2pt]
 & 24 & 6/18 & 50.00 & 52.80 & 52.77 & 54.72 & 54.62 & 54.58 & 3/11 \\
 &  & 9/15 & 50.20 & 54.57 & 54.57 & 55.13 & 55.14 & 55.12 & 3/11 \\
 &  & 12/12 & 55.18 & 55.18 & 55.19 & 55.19 & 55.19 & 55.19 & 5/11 \\
\bottomrule
\end{tabular*}

\end{table}

\paragraph{Ordered tests.}
On multiclass tasks, Spectral must beat both centroids in BA at the high split, first with $8(K-1)$ labels and then with 24. Across all tasks the gain over Base must be larger on the high than the most even split with 24 labels. By Lemma~\ref{lem:group}, the $0.05$ thresholds under independence are 11 of 14 and 18 of 25 wins. Each mean contrast must also be positive on each encoder and after omitting any one source. Testing stops at the first failure.

All three tests passed with 12/14, 13/14 and 21/25 wins. The one-sided bounds were $0.00647$, $0.00092$ and $0.00046$. Spectral beat Pooled on every multiclass source in both tests. Cap won on TREC and SciNLI in the first and TREC in the second. At 24 labels, the gain over Base rose from $-0.09$ to $1.35$ points as the split became less even, a difference of $1.44$. These bounds concern training draws on a fixed convenience sample.

\paragraph{Where the gains come from.}
For the least sampled classes, recall ranks Pooled first, Spectral second and Cap third on all 14 multiclass sources under both high splits. In the first test, classes with two, six and eight labels contribute $-2.815$, $+0.614$ and $+3.354$ BA points against Pooled. Against Cap they contribute $+0.69$, $-0.05$ and $-0.23$. Pooled beats Spectral on ten of eleven binary sources at $(2,6)$.

\paragraph{Sensitivity.}
Removing 265 queries similar to training candidates preserves all three win counts. Ten sources per budget win in both 60-draw halves, which share queries. Weighting domains equally gives gains of $0.42$ and $0.30$ BA points over Cap. When we also counted one vote per domain after scoring, the three counts became $4/6$, $6/6$ and $10/11$. Cap led on questions and science in the first comparison. The first bound rises to $11/32$ under independent domains, so the later counts are descriptive.

\paragraph{Public text overlap.}
We searched public corpora for complete inputs or fields of at least eight alphanumeric tokens. The \href{https://huggingface.co/datasets/facebook/wiki_dpr}{DPR Wikipedia snapshot} contains 148 of 480 \href{https://huggingface.co/datasets/ibm-research/claim_stance}{IBM Claim Stance} claims at this threshold and 190 with no length cutoff, but no complete topic--claim pair. Excluding all 190 preserves the win counts. Omitting IBM gives $12/14$, $13/14$ and $21/24$.

\end{document}